\documentclass[10pt,twocolumn,letterpaper]{article}
\usepackage[pagenumbers]{cvpr}

\usepackage{xcolor}
\usepackage{colortbl}
\usepackage{tabularx}
\usepackage{booktabs}
\usepackage{multirow}
\usepackage{array}
\usepackage{amsmath,amssymb}
\usepackage{algorithm}
\usepackage{algpseudocode}

\newcolumntype{Y}{>{\centering\arraybackslash}X}
\definecolor{oursrow}{HTML}{FBF3DC}            
\definecolor{blockrow}{gray}{0.93}             
\definecolor{refgray}{gray}{0.45}              
\definecolor{venuegray}{gray}{0.42}
\definecolor{dropgreen}{RGB}{27,138,90}        
\definecolor{rankblue}{RGB}{24,92,196}         
\definecolor{rankgreen}{RGB}{22,135,72}        
\newcommand{\tbest}[1]{\textbf{#1}}                    
\newcommand{\tsecond}[1]{\textcolor{rankblue}{#1}}     
\newcommand{\tthird}[1]{\textcolor{rankgreen}{#1}}     
\newcommand{\venue}[1]{\,{\fontsize{6.5}{7}\selectfont\textcolor{venuegray}{\texttt{(#1)}}}}

\newcommand{\refrow}[1]{\textcolor{refgray}{#1}}

\usepackage{amsthm}
\newtheorem{proposition}{Proposition}
\newtheorem{corollary}{Corollary}
\AtBeginDocument{\crefname{proposition}{Prop.}{Props.}\crefname{corollary}{Cor.}{Cors.}}
\makeatletter
\newcommand{\suppref}[1]{the supplement}
\newcommand{\suppshort}[1]{supp.}
\makeatother
\renewcommand{\dbltopfraction}{0.85}      

\definecolor{tokenband}{RGB}{238,238,238}
\definecolor{oursband}{RGB}{252,240,240}

\definecolor{GBBand}{HTML}{ECECEC}
\definecolor{GBMuted}{HTML}{626262}
\definecolor{GBRate}{HTML}{348566}
\definecolor{GBOurs}{HTML}{FFF0DC}

\usepackage{amsmath,amssymb,xcolor}
\usepackage{algorithm}
\usepackage{algpseudocode}

\definecolor{cpgreen}{HTML}{18794E}
\definecolor{cpblue}{HTML}{407FA3}

\newcommand{\cmark}{\textcolor{green!50!black}{$\checkmark$}}
\newcommand{\xmark}{\textcolor{red!70!black}{$\times$}}

\newcommand{\PaperTableSetup}{%
  \small
  \setlength{\heavyrulewidth}{0.65pt}%
  \setlength{\lightrulewidth}{0.35pt}%
  \setlength{\cmidrulewidth}{0.3pt}%
  \setlength{\arrayrulewidth}{0.3pt}%
  \renewcommand{\arraystretch}{1.16}%
  \setlength{\tabcolsep}{4pt}%
  \setlength{\aboverulesep}{0.55ex}%
  \setlength{\belowrulesep}{0.65ex}%
}
\definecolor{PaperHeaderFill}{gray}{1}
\definecolor{PaperGroupFill}{gray}{1}
\definecolor{PaperOursFill}{gray}{0.85}
\newcommand{\PaperTableHeader}{}

\newcommand{\PaperTableOurs}{\rowcolor{oursrow}}

\definecolor{PaperMetricFill}{gray}{1}
\newcolumntype{H}{>{\columncolor{PaperMetricFill}\centering\arraybackslash}X}
\newcolumntype{h}{>{\columncolor{PaperMetricFill}}c}

\graphicspath{{figures/}}
\usepackage{stfloats}
\usepackage{microtype}
\definecolor{cvprblue}{rgb}{0.21,0.49,0.74}
\usepackage[pagebackref,breaklinks,colorlinks,allcolors=cvprblue]{hyperref}
\renewcommand{\suppref}[1]{\cref{#1}}
\renewcommand{\suppshort}[1]{\cref{#1}}
\makeatletter
\patchcmd{\@maketitle}{\vspace*{12pt}}{\vspace*{0pt}}{}{}
\makeatother

\title{Don't Lose the Reference: Preserving Visual Grounding under Token Compression}

\newcommand{\emailErqiFang}{fangeq2024@mail.sustech.edu.cn}
\newcommand{\emailXiaoyuZhang}{xz573@cam.ac.uk}
\newcommand{\emailHongmingLiang}{202430840941@mail.scut.edu.cn}
\newcommand{\emailJiaqiLiu}{liujiaqi@mail.dlut.edu.cn}
\newcommand{\emailJunzhiLiu}{fosuedu\_ljz@163.com}
\newcommand{\emailXuhangChen}{xuhangc@hzu.edu.cn}
\newcommand{\emailQiYangXiao}{xiaoqiyang1@mails.gdut.edu.cn}
\newcommand{\emailAoduoLi}{3123009124@mail2.gdut.edu.cn}
\newcommand{\emailChiManPun}{cmpun@umac.mo}
\newcommand{\emailWeihuangLiu}{nifangbaage@gmail.com}

\author{%
Erqi Fang\textsuperscript{1}\thanks{Equal contribution.}\hspace{0.7em}
Xiaoyu Zhang\textsuperscript{2,*}\hspace{0.7em}
Hongming Liang\textsuperscript{3}\hspace{0.7em}
Jiaqi Liu\textsuperscript{4}\hspace{0.7em}
Junzhi Liu\textsuperscript{5}\\
Xuhang Chen\textsuperscript{6}\hspace{0.7em}
Qiyang Xiao\textsuperscript{7}\hspace{0.7em}
Aoduo Li\textsuperscript{7}\hspace{0.7em}
Chi-Man Pun\textsuperscript{8}\hspace{0.7em}
Weihuang Liu\textsuperscript{9}\thanks{Corresponding author.}\\[4pt]
\begin{minipage}{\linewidth}\centering
\mbox{\textsuperscript{1} Southern University of Science and Technology}\quad
\mbox{\textsuperscript{2} University of Cambridge}\\
\mbox{\textsuperscript{3} South China University of Technology}\quad
\mbox{\textsuperscript{4} Dalian University of Technology}\\
\mbox{\textsuperscript{5} Foshan University}\quad
\mbox{\textsuperscript{6} Huizhou University}\quad
\mbox{\textsuperscript{7} Guangdong University of Technology}\\
\mbox{\textsuperscript{8} University of Macau}\quad
\mbox{\textsuperscript{9} City University of Hong Kong}
\end{minipage}\\[-1pt]
{\small\ttfamily \emailErqiFang \quad \emailXiaoyuZhang \quad \emailHongmingLiang}\\[-2pt]
{\small\ttfamily \emailJiaqiLiu \quad \emailJunzhiLiu \quad \emailXuhangChen}\\[-2pt]
{\small\ttfamily \emailQiYangXiao \quad \emailAoduoLi \quad \emailChiManPun \quad \emailWeihuangLiu}\\[0pt]
{\small \href{https://github.com/Furkeyfang/frame-p}{github.com/Furkeyfang/frame-p}}%
}

\begin{document}
\maketitle
\newcommand{\stdQaFrameN}{81.1}
\newcommand{\stdQaRetN}{95}
\newcommand{\stdQaRefN}{74.4}
\newcommand{\stdQaRefNameN}{IVC-Prune}
\newcommand{\stdQaGainN}{+7.1}
\newcommand{\stdQaLoN}{+6.7}
\newcommand{\stdQaHiN}{+7.5}
\newcommand{\stdQaNoTuneN}{+7.1}
\newcommand{\stdQaSigN}{all five}
\newcommand{\stdQaOgN}{+9.7}
\newcommand{\stdQaFrameE}{72.2}
\newcommand{\stdQaRetE}{84}
\newcommand{\stdQaRefE}{62.7}
\newcommand{\stdQaRefNameE}{IVC-Prune}
\newcommand{\stdQaGainE}{+10.2}
\newcommand{\stdQaLoE}{+9.7}
\newcommand{\stdQaHiE}{+10.8}
\newcommand{\stdQaNoTuneE}{+10.2}
\newcommand{\stdQaSigE}{all five}
\newcommand{\stdQaOgE}{+15.6}
\newcommand{\stdQaNone}{85.5}
\newcommand{\stdQbFrameN}{84.6}
\newcommand{\stdQbRetN}{96}
\newcommand{\stdQbRefN}{81.4}
\newcommand{\stdQbRefNameN}{IVC-Prune}
\newcommand{\stdQbGainN}{+3.6}
\newcommand{\stdQbLoN}{+3.2}
\newcommand{\stdQbHiN}{+4.0}
\newcommand{\stdQbNoTuneN}{+3.6}
\newcommand{\stdQbSigN}{all five}
\newcommand{\stdQbOgN}{+5.7}
\newcommand{\stdQbFrameE}{75.9}
\newcommand{\stdQbRetE}{86}
\newcommand{\stdQbRefE}{74.5}
\newcommand{\stdQbRefNameE}{IVC-Prune}
\newcommand{\stdQbGainE}{+2.0}
\newcommand{\stdQbLoE}{+1.5}
\newcommand{\stdQbHiE}{+2.5}
\newcommand{\stdQbNoTuneE}{+1.9}
\newcommand{\stdQbSigE}{two of the five}
\newcommand{\stdQbOgE}{+6.0}
\newcommand{\stdQbNone}{88.3}
\newcommand{\stdQcFrameN}{88.2}
\newcommand{\stdQcRetN}{98}
\newcommand{\stdQcRefN}{86.9}
\newcommand{\stdQcRefNameN}{resize}
\newcommand{\stdQcGainN}{+1.4}
\newcommand{\stdQcLoN}{+1.1}
\newcommand{\stdQcHiN}{+1.8}
\newcommand{\stdQcNoTuneN}{+1.5}
\newcommand{\stdQcSigN}{three of the five}
\newcommand{\stdQcOgN}{+2.2}
\newcommand{\stdQcNone}{89.6}
\newcommand{\stdQbBigCut}{22.5}
\newcommand{\stdQbBigGap}{9.6}
\newcommand{\stdQbBigSmaller}{95}
\newcommand{\stdQbSmallGain}{10.4}
\newcommand{\stdQaBigGain}{8.2}

\begin{abstract}
Training-free visual token compression preserves most of the accuracy of vision--language models (VLMs) on visual
question answering, but far less on visual grounding.
We trace this gap to how a box is predicted: a box is the position of the target measured from the origin of the
image.
With rotary position embeddings, the origin can reach the prediction through exactly three channels: the position
ids of other visual tokens, those of the tokens around the image, and the visual features; compression can remove
only the first.
Based on this, we design an origin attribution probe, which together with controlled keep sets shows that
Qwen2.5-VL and Qwen3-VL read the origin from the first row of the token grid, InternVL3.5 from its global thumbnail,
GLM-4.6V mostly from outside the grid once the image is compressed, and MiMo-VL hardly from position ids at all.
The channel is thus learned, and existing criteria retain a grid origin only as a by-product.
We then propose FRAME-P, a training-free method that retains a reference frame on the grid origin where the
attention drops it and locates the evidence with the token about to write the first coordinate.
On GRIP, a grounding benchmark that we build from ten datasets, FRAME-P is significantly better than the strongest
of eleven official methods in all 18 comparisons across three VLMs, and on the standard RefCOCO test splits it
improves Qwen2.5-VL at $1/9$ of the visual tokens from $\stdQaRefN\%$ to $\stdQaFrameN\%$ ($\stdQaNone\%$
uncompressed).
\end{abstract}

\providecommand{\todo}[1]{\textcolor{red}{[#1]}}
\providecommand{\tbd}[1]{\textcolor{red}{[#1]}}

\section{Introduction}
\label{sec:intro}

\begin{figure}[t]
  \centering
  \includegraphics[width=0.94\linewidth]{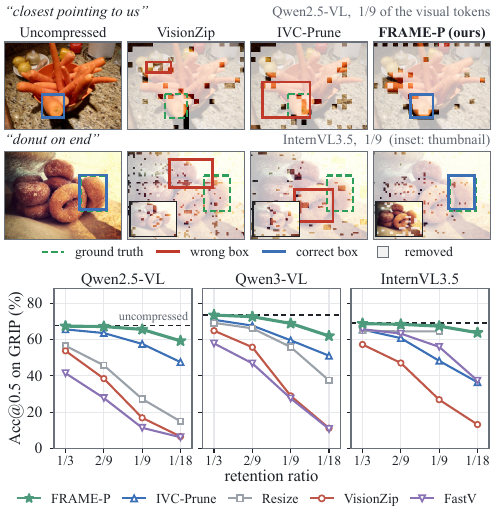}
  \caption{\textbf{Token compression breaks grounding, and a reference frame restores it.}
  Top: examples from GRIP at $1/9$ of the visual tokens on Qwen2.5-VL and InternVL3.5, with the removed tokens
  masked (inset: the thumbnail of InternVL3.5).
  VisionZip and IVC-Prune retain tokens on and around the target but predict a displaced box.
  FRAME-P also retains the reference of each model, part of the first row of the token grid on Qwen2.5-VL and most
  of the thumbnail on InternVL3.5, and localizes the target.
  Bottom: Acc@0.5 on GRIP dev at four retention ratios.}
  \label{fig:teaser}
\end{figure}

Visual tokens account for much of the input to vision--language models (VLMs), making token compression an
important approach to efficient inference~\cite{chen2024image,zhang2024sparsevlm,yang2024visionzip,alvar2025divprune,sun2026ivcprune}.
Existing training-free methods retain much of the performance on visual question answering, but degrade more
sharply on visual grounding~\cite{endo2025feather,wen2025token,chien2025gap,huang2026nuwa}.
As shown in \cref{fig:teaser}, retaining tokens on the target can still produce a displaced box.
This raises a question: what information does grounding require beyond the target itself?

We investigate this question through controlled token selection and position interventions.
A bounding box locates the target relative to the whole image, so the retained tokens must provide both target
content and a spatial reference.
On Qwen2.5-VL and Qwen3-VL, adding the first row of the token grid improves grounding even when the entire target
is retained, compared with adding the same number of random tokens.
Changing only the positions of this row moves the predicted box in the opposite direction, while shifting the
target and reference together leaves it nearly unchanged.
These results identify row~0 as a reference for the predicted position, explaining why target coverage alone
cannot ensure accurate grounding.

The source of this reference varies across models.
For models that use positions only through rotary embeddings, we distinguish three sources: position differences
within the visual grid, differences to tokens outside the grid, and positional information in visual features.
We develop an origin attribution probe that measures responses to position and feature shifts.
Together with controlled keep sets, it identifies different reference sources across five VLMs, including row~0,
a global thumbnail, and sources outside the visual grid.
A training intervention further shows that reference dependence can change, indicating that it is learned rather
than fixed by architecture.
Consequently, a compression method must identify which reference is vulnerable to pruning and whether its
selection already preserves it.

Based on these findings, we propose FRAME-P, a training-free method that selects target evidence and preserves
the reference when needed.
It uses the attention of a probe token placed just before the first output coordinate, mixed with instruction
attention, to select the evidence.
A reserved share of the token budget preserves reference tokens where the selection would otherwise lose them.
Pruning occurs once inside the language model; the probe is then removed, so generation needs no forced
answer prefix.

We evaluate FRAME-P on GRIP, a benchmark of 4{,}597 expressions drawn from ten grounding datasets, and on the
RefCOCO family.
FRAME-P significantly outperforms the strongest official baseline in all 18 GRIP comparisons across three VLMs.
On the standard test splits, it raises Qwen2.5-VL's average accuracy from $\stdQaRefN\%$ to $\stdQaFrameN\%$ while
retaining $1/9$ of visual tokens.
In summary:
\begin{itemize}
  \item An analysis and diagnostic protocol that identify model-dependent spatial references and explain their
  role in grounding under compression.
  \item FRAME-P, which combines coordinate-directed evidence selection with reference preservation where needed.
  \item GRIP, a benchmark covering eight grounding capabilities, with evaluations across models and token budgets.
\end{itemize}

\providecommand{\todo}[1]{\textcolor{red}{[#1]}}

\section{Related Work}
\label{sec:related}

\textbf{Visual token compression.}
Training-free methods retain a subset of the visual tokens~\cite{shao2026survey}, chosen inside the language model
by the attention of the text~\cite{chen2024image,zhang2024sparsevlm,xing2025pyramiddrop} or by other in-model
scores~\cite{wen2025stop,jia2026s2prune,sun2026ivcprune}, or before it by the attention of the visual
encoder~\cite{yang2024visionzip,zhang2025vispruner,wang2024cls}, by diversity~\cite{alvar2025divprune,
zhang2025cdpruner} or by preserved information~\cite{tan2025tokencarve}; trained compressors such as
PVC~\cite{yang2025pvc} instead adapt the model to fewer tokens.
They maintain most of the accuracy on visual question answering, while localization degrades far
more~\cite{endo2025feather,wen2025token,chien2025gap,huang2026nuwa}.
Recent compression benchmarks cover question answering, OCR, reasoning and
hallucination~\cite{liao2026vtcbench,peng2026uniprunebench} but not grounding, which is the gap that GRIP fills.

\textbf{Grounding under compression.}
GAP~\cite{chien2025gap} restores referring-expression comprehension by keeping the original position ids after
pruning, and FEATHER~\cite{endo2025feather} adds uniform sampling because early pruning discards the top of the
image.
N\"uwa~\cite{huang2026nuwa} retains the most salient token of every region as a spatial anchor,
Bifocal~\cite{yin2026bifocal} adds a pooled view of the whole image, LiteLVLM~\cite{lee2026litelvlm} retains the
referred region for pixel grounding, and IVC-Prune~\cite{sun2026ivcprune} retains the tokens whose rotary rotations
make them implicit coordinates.
These designs are the same for every model.
In contrast, we measure from which tokens each model reads its origin, find that the answer differs between models,
and retain a reference only where the measurement shows that compression removes it.

\textbf{Positions and coordinates in VLMs.}
Attention sinks~\cite{kang2025see} and register-like tokens~\cite{darcet2024registers} carry global information,
the attention of the text concentrates on the top-left corner under M-RoPE~\cite{huang2026revisiting}, and recent
studies analyze the localization circuits of uncompressed VLMs~\cite{schaumloeffel2026mechanisms} and show
that in deep layers existing training-free methods are no better than random pruning~\cite{wang2026worse}.
We complement them with an intervention on the origin itself (\cref{sec:inv-channels}).

\providecommand{\todo}[1]{\textcolor{red}{[#1]}}
\providecommand{\mV}{\mathcal{V}}
\providecommand{\mS}{\mathcal{S}}
\providecommand{\mT}{\mathcal{T}}
\providecommand{\mF}{\mathcal{R}}   %
\providecommand{\mE}{\mathcal{E}}

\section{Why Does Token Compression Break Grounding?}
\label{sec:investigation}

Existing methods select important~\cite{chen2024image,zhang2024sparsevlm,xing2025pyramiddrop,sun2026ivcprune,
yang2024visionzip,zhang2025vispruner} or diverse~\cite{alvar2025divprune,wen2025stop,zhang2025cdpruner} visual tokens.
Grounding also requires a reference for locating the target in the whole image.
We investigate where this reference comes from and when compression removes it.
\label{sec:inv-pre}
We study Qwen2.5-VL~\cite{bai2025qwen25vl}, Qwen3-VL~\cite{qwen3vl}, MiMo-VL~\cite{mimovl} and
GLM-4.6V~\cite{glm46v} (M-RoPE~\cite{wang2024qwen2vl}), and InternVL3.5~\cite{wang2025internvl35}
(tiles, a global thumbnail and 1-D positions).
Compression keeps $B=\lceil rN\rceil$ of $N$ visual tokens $\mV$ with their original position IDs.
On 1{,}019 single-target GRIP dev samples at $r=1/9$, controlled sets retain all target tokens $\mT$ covered
by the ground-truth box and compare a candidate reference against equally many random context tokens
(paired-bootstrap 95\% CIs in \suppref{app:more-findings,app:origin-results}).

\begin{figure*}[t]
  \centering
  \includegraphics[width=0.88\linewidth]{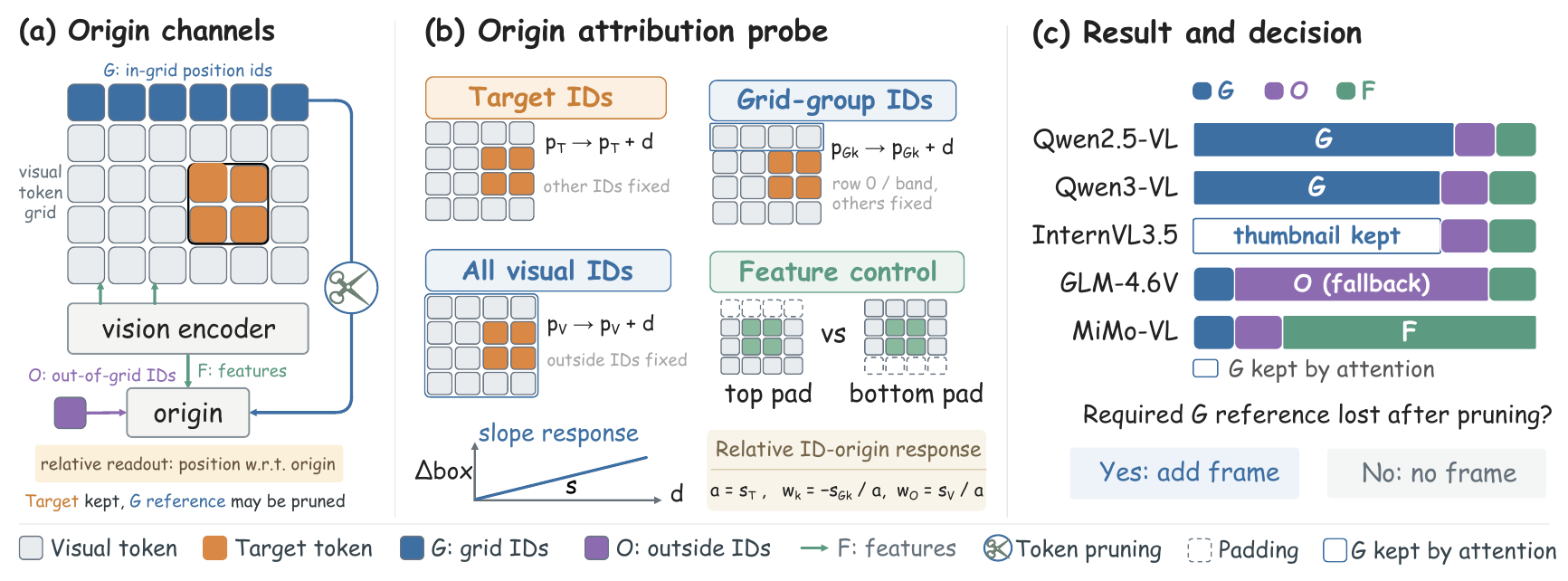}
  \caption{Origin attribution protocol.
  (a)~Origin cues come from position differences to other visual (G) or non-visual (O) tokens, or from visual
  features (F). Pruning may remove a G reference while retaining the target.
  (b)~ID-shift probes measure box-centre displacement slopes with content fixed. Feature controls replace target
  features using top- versus bottom-padded encodings, with IDs fixed.
  (c)~Diagnostics under the tested keep sets guide frame selection. InternVL3.5 is assessed using thumbnail
  controls rather than 2-D ID shifts. Bars are schematic, not measured contribution proportions.
  Quantitative evidence is in \cref{fig:evidence,fig:attribution}.}
  \label{fig:channels}
\end{figure*}

\subsection{Three Channels for the Origin}
\label{sec:inv-channels}

Under rotary embeddings, attention depends on position ids through their differences:
$R_{\theta}(p_q)^{\top}R_{\theta}(p_i)=R_{\theta}(p_i-p_q)$.
For a fixed prompt, we distinguish three sources of position information (\cref{fig:channels}):
differences to other visual tokens (G), differences to non-visual tokens such as the image-start token (O), and
visual features that encode position (F).
Pruning directly removes context from G while preserving the retained target's input features and position ids.

The origin attribution probe shifts one group's row ids while keeping content fixed.
We measure the displacement of the predicted box centre per row of offset, denoted $s_X$ for group $X$.
Let $G_1,\dots,G_m$ partition the visual context and $\mathcal{N}$ contain the non-visual tokens.
A common shift preserves all position differences, giving the first-order relation
\begin{equation}
  s_{\mT}+\textstyle\sum_k s_{G_k}+s_{\mathcal{N}}=0.
  \label{eq:sumrule}
\end{equation}
Normalizing by $a=s_{\mT}$ gives origin weights $w_k=-s_{G_k}/a$ and $w_{\mathrm{O}}=-s_{\mathcal{N}}/a$.
At shifts of one and two rows the measured residual of \cref{eq:sumrule} is at most $0.04$ rows per row, with
an interval that contains zero on all four models, whereas shifts of four rows are no longer additive
(\suppshort{tab:closure-small}).
The weights therefore compare reference sensitivity rather than define an exact percentage breakdown.

To test F, we replace target features with those re-encoded after padding the image above, keeping position ids
fixed and using bottom padding as a control.
A stronger response to this feature shift than to id shifts indicates greater reliance on feature-encoded position.
The probe uses forward passes; derivations, offsets and sample subsets are in
\suppref{app:origin-theory,app:origin-results}.

\begin{figure*}[t]
  \centering
  \includegraphics[width=0.92\linewidth]{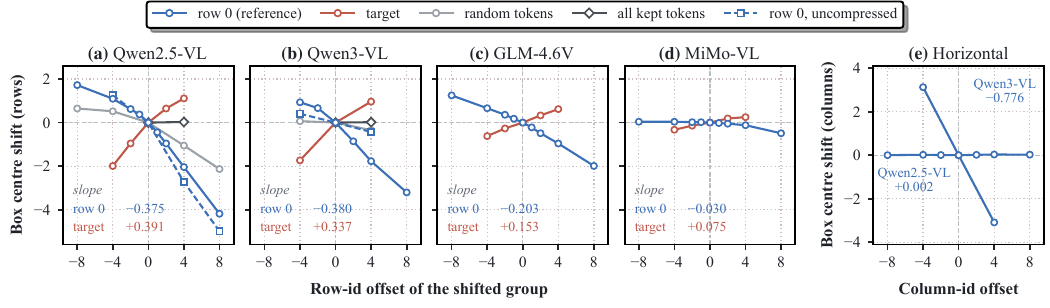}
  \caption{Position shifts reveal the reference used for box prediction.
  We add an offset $d$ to the row (a--d) or column (e) position ids of one group of retained tokens, with their
  content unchanged, and measure how far the predicted box centre moves (solid: target plus row~0 at $r = 1/9$;
  dashed: uncompressed; numbers: slopes).
  (a, b)~On the Qwen models, shifting row~0 moves the box in the opposite direction, shifting the target moves it in
  the same direction, and shifting all tokens together does not move it.
  (c, d)~Row~0 moves the box of GLM-4.6V half as much and hardly moves that of MiMo-VL.
  (e)~Shifting row~0 horizontally moves the boxes of Qwen3-VL only.}
  \label{fig:anchor}
\end{figure*}

\subsection{Probe Results: Five Models, Three Paths}
\label{sec:inv-paths}

We apply position and feature shifts to the four models with 2-D position ids and controlled keep sets to
InternVL3.5 (\cref{fig:anchor,fig:attribution}).

\begin{figure}[t]
  \centering
  \includegraphics[width=\linewidth]{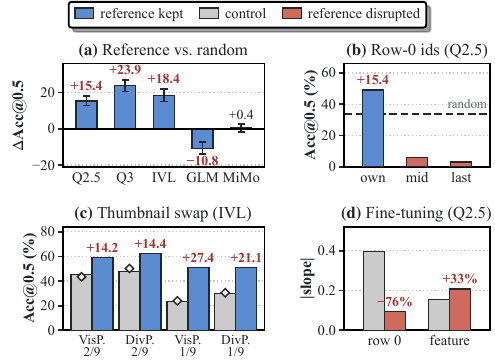}
  \caption{Evidence for the reference.
  (a)~Accuracy gain when the candidate reference (row~0; the thumbnail on InternVL3.5) replaces equally many
  random context tokens, with the whole target retained ($r = 1/9$; bars: 95\% CI).
  (b)~On Qwen2.5-VL, row-0 tokens given the row ids of a middle or the last row lose their benefit (dashed:
  target plus random tokens).
  (c)~On InternVL3.5, thumbnail tokens swapped into official keep sets restore accuracy at the same budget;
  random tile tokens (diamonds) do not.
  (d)~Fine-tuning Qwen2.5-VL with random offsets on row-0 ids weakens its response to row~0 and strengthens
  that to the features, relative to the same offsets on random context tokens (grey).}
  \label{fig:evidence}
\end{figure}

\label{sec:inv-anchor}
On the Qwen models, retaining the target alone is insufficient.
Replacing random context with row~0 improves Acc@0.5 by $15.4$ and $23.9$ percentage points on Qwen2.5-VL and
Qwen3-VL, respectively, with all target tokens retained (\cref{fig:evidence}(a)).
Assigning the same row-0 tokens the position ids of an interior or bottom row largely removes this benefit
(\cref{fig:evidence}(b)), showing that their contribution depends on position.

The shift test reveals a relative readout (\cref{fig:anchor}(a, b)).
Moving row~0 downward shifts the box upward; moving the target gives a similar displacement in the opposite
direction, and shifting both together leaves the box nearly unchanged.
This supports $\alpha\,(\text{target}-\text{reference})$, with row~0 providing the main vertical reference.
A scan by horizontal bands locates the same region (\suppshort{fig:profile}).
Moving row~0 horizontally also shifts Qwen3-VL's boxes, but has little effect on Qwen2.5-VL
(\cref{fig:anchor}(e)).

\begin{figure}[t]
  \centering
  \includegraphics[width=0.9\linewidth]{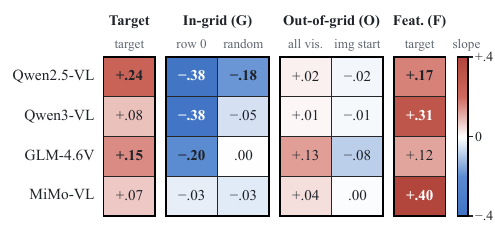}
  \caption{Origin attribution on the four VLMs with 2-D position ids.
  Slope of the predicted box centre (token rows per row of offset) when the row ids of one token group, or the
  features of the target, are shifted; row~0 is measured in the target-plus-row-0 keep set and the other groups in
  the target-plus-random set.}
  \label{fig:attribution}
\end{figure}

InternVL3.5 instead benefits from the global thumbnail.
Replacing equally many random tile tokens with the thumbnail improves accuracy by $18.4$ points while retaining
the entire target (\cref{fig:evidence}(a)).
Swapping thumbnail tokens into the official keep sets of VisPruner and DivPrune raises their accuracy by $14$ to
$27$ points at the same budget, whereas as many random tile tokens change nothing (\cref{fig:evidence}(c)).
Its mid-layer attention already retains thumbnail tokens; we do not apply the 2-D shift probe to this model.

GLM-4.6V relies mainly on a reference outside the grid under compression.
Shifting all visual ids moves the box almost as much as shifting the target alone, with much of the outside
response traced to the image-start token.
It responds to row~0 when present, but retaining that row lowers accuracy by $10.8$ points, with boxes placed
$2.6$ rows too high (\suppshort{tab:newmodels-sets}).
MiMo-VL responds weakly to id shifts; its feature-shift response is more than five times its target-id response
(\cref{fig:attribution}).
Thus, the models differ in whether grid tokens supply a useful reference.

\subsection{What Determines the Reference?}
\label{sec:inv-why}

Architecture alone does not determine reference dependence.
MiMo-VL shares Qwen2.5-VL's vision encoder design, position scheme and coordinate format, yet responds differently
to the probe.
Linear probes recover token rows from the visual features of all four models with 2-D ids, showing that feature
position is available even when the model relies on a grid reference (\suppshort{app:root}).

Training can alter this dependence (\cref{fig:evidence}(d), \cref{tab:lora}).
We fine-tune Qwen2.5-VL with LoRA while adding random row offsets to the position ids of row~0; a control run
applies the same offsets to equally many random context tokens.
After the row-0 offsets, the row-0 slope falls to a quarter of its magnitude and the feature-shift response rises
by a third.
The benefit of row~0 under compression shrinks with it: keeping row~0 instead of random context adds $10.0$
points, against $19.7$ after the control.
The control leaves both slopes within $0.003$ of the base model, and neither run lowers the uncompressed
accuracy, although accuracy on the compressed diagnostic sets falls after the row-0 offsets (\suppshort{app:root}).
The reference a model uses is thus learned, and training can move it without changing the architecture.

\begin{table}[t]
  \centering
  \caption{Fine-tuning test on Qwen2.5-VL. Random row offsets are applied during LoRA fine-tuning to the position
  ids of row~0 (row-0 FT) or of equally many random context tokens (control FT). Slopes in token rows per row of
  offset; the gain compares target plus row~0 with target plus random tokens at $r=1/9$.}
  \label{tab:lora}
  \PaperTableSetup
  \footnotesize
  \renewcommand{\arraystretch}{1.0}
  \setlength{\aboverulesep}{0.35ex}
  \setlength{\belowrulesep}{0.4ex}
  \setlength{\tabcolsep}{3pt}
  \begin{tabularx}{\columnwidth}{@{}lYYY@{}}
    \toprule
    & Base & Control FT & Row-0 FT \\
    \midrule
    Row-0 id slope & $-0.39$ & $-0.40$ & $\mathbf{-0.09}$ \\
    Target-feature shift & $+0.16$ & $+0.16$ & $\mathbf{+0.21}$ \\
    Gain from row~0 (points) & $+15.3$ & $+19.7$ & $\mathbf{+10.0}$ \\
    \midrule
    Uncompressed Acc@0.5 (\%) & 67.6 & 68.0 & 68.7 \\
    \bottomrule
  \end{tabularx}
\end{table}

\subsection{Implications for Compression Methods}
\label{sec:inv-accident}

Existing selection criteria do not identify the reference used by each model.
Even spatial methods such as IVC-Prune~\cite{sun2026ivcprune} and N\"uwa~\cite{huang2026nuwa} apply a fixed rule.
Replacing the row-0 tokens kept by DivPrune, CDPruner and VisionZip with random tokens reduces
accuracy by a relative $29$--$46\%$ at $1/9$, exceeding matched removals elsewhere (\suppshort{fig:selection}).

\begin{figure}[t]
  \centering
  \includegraphics[width=\linewidth]{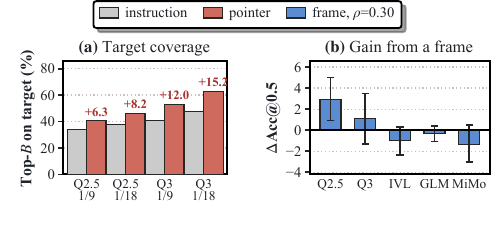}
  \caption{From token selection to the frame decision.
  (a)~Share of the top-$B$ tokens on the target when scored by instruction attention or by the pointer (tune).
  (b)~Accuracy gain on tune from reserving a share $\rho = 0.30$ of the budget for the reference, row~0 or the
  thumbnail (mean of $1/9$ and $1/18$; bars: 95\% CI).}
  \label{fig:decision}
\end{figure}

\label{sec:inv-pointer}
Selecting target evidence requires a complementary cue.
Attention from the token about to generate the first coordinate selects more target tokens than instruction
attention: $41\%$ versus $34\%$ on Qwen2.5-VL at $1/9$, with the same trend on Qwen3-VL (\cref{fig:decision}(a)).
Yet these pointer-selected sets retain few row-0 tokens and produce downward box drift on Qwen2.5-VL.
Better target coverage therefore does not ensure a reliable reference.

These findings motivate protecting the reference when selection would lose it.
Reserving budget for the reference raises tune accuracy only on the Qwen models, though its interval
includes zero on Qwen3-VL (\cref{fig:decision}(b)).

\providecommand{\mV}{\mathcal{V}}
\providecommand{\mS}{\mathcal{S}}
\providecommand{\mF}{\mathcal{R}}   %
\providecommand{\mE}{\mathcal{E}}
\providecommand{\mQ}{\mathcal{Q}}
\providecommand{\todo}[1]{\textcolor{red}{[#1]}}

\section{FRAME-P: Keeping the Frame of Reference}
\label{sec:method}

\begin{figure*}[t]
  \centering
  \includegraphics[width=\linewidth,trim=9 2 6 6,clip]{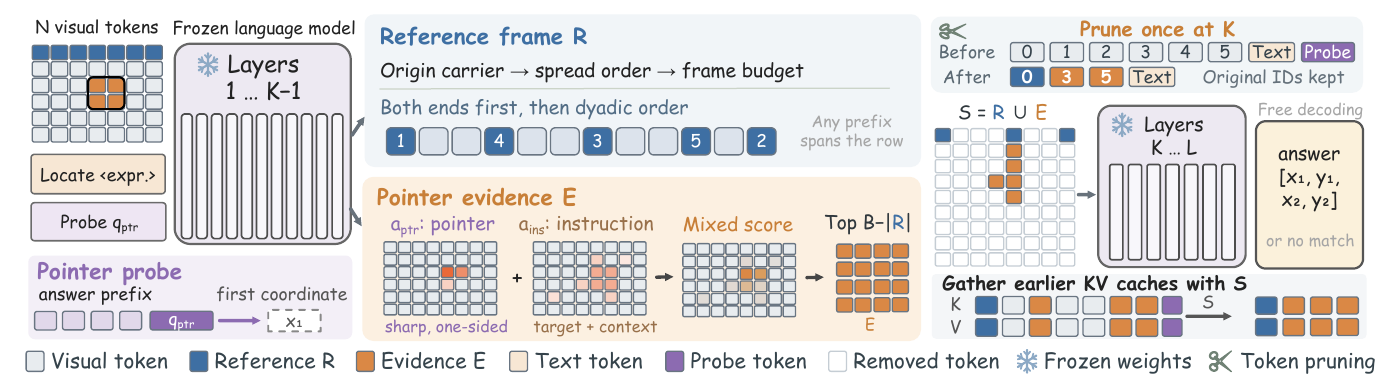}
  \caption{Overview of FRAME-P. Pointer-probe and instruction attention score visual evidence at layer $K-1$.
  Reference tokens are reserved only when selection would otherwise lose them. The remaining budget goes to
  the highest-scored tokens. At layer $K$, unselected visual tokens and the probe are removed from the sequence
  and earlier KV caches. Retained tokens keep their original position IDs. Grids and attention maps are illustrative.}
  \label{fig:method}
\end{figure*}

Based on the findings in \cref{sec:investigation}, we propose FRAME-P, which combines target evidence with a
reference frame when needed.
As shown in \cref{fig:method}, we score visual tokens using attention from a coordinate-prediction probe and the
instruction, reserve reference tokens where necessary, and fill the remaining budget with the highest-scored evidence.
It prunes once at layer $K$ without weight updates (\suppshort{alg:framep}).

\subsection{Pointer Evidence}
\label{sec:m-pointer}

To identify tokens relevant to localization, we append the model's fixed answer prefix as a pointer probe.
Its last token $q_{\text{ptr}}$ precedes the first coordinate and provides a focused attention cue for the target.
We combine it with instruction attention to preserve surrounding context.
Let $\bar A^{(K-1)}$ denote head-averaged attention at layer $K-1$, and $\mQ_{\text{ins}}$ the instruction tokens
between the image and the probe.
For each visual token $i\in\mV$, we normalize both maps over the image:
\begin{align}
  a_{\text{ptr}}(i) &= \frac{\bar A^{(K-1)}[q_{\text{ptr}},i]}
    {\sum_{j\in\mV}\bar A^{(K-1)}[q_{\text{ptr}},j]}, \\
  a_{\text{ins}}(i) &= \frac{\sum_{q\in\mQ_{\text{ins}}}\bar A^{(K-1)}[q,i]}
    {\sum_{j\in\mV}\sum_{q\in\mQ_{\text{ins}}}\bar A^{(K-1)}[q,j]}.
\end{align}
The selection score is
\begin{equation}
  s(i)=\lambda\,a_{\text{ptr}}(i)+(1-\lambda)\,a_{\text{ins}}(i).
  \label{eq:score}
\end{equation}
The shared weight $\lambda=0.75$ is selected on tune.
The probe is used only to score tokens and is removed before generation, leaving the answer unconstrained.

\subsection{Reference Frame}
\label{sec:m-frame}

An explicit frame is needed when the model relies on visual reference tokens that its attention does not preserve.
On the Qwen models, these tokens lie on row~0.
InternVL3.5 also uses a visual reference, but its attention already selects thumbnail tokens; GLM-4.6V and MiMo-VL
rely mainly on other sources.
We thus give an explicit frame to the Qwen models and use attention selection alone elsewhere.

For Qwen, we spread the frame across row~0 to avoid the one-sided coverage produced by attention
(\suppshort{app:row0attn}).
The order starts at the two endpoints, followed by intermediate columns in dyadic order.
Given $B=\lceil rN\rceil$ and grid width $w$, the frame $\mF$ contains the first
\begin{equation}
  |\mF|=\min\big(\operatorname{round}(\rho B),\;\lceil c w\rceil,\;B-1\big)
  \label{eq:frame}
\end{equation}
tokens in this order.
We set $c=0.5$ to cap the frame at half a row and leave the rest for evidence.
The keep set is
\begin{equation}
  \mE=\operatorname{top}_{B-|\mF|}\{s(i):i\in\mV\setminus\mF\},\quad
  \mS=\mF\cup\mE.
\end{equation}
When $\rho=0$, $\mF$ is empty and all $B$ tokens are selected by $s$.
For InternVL3.5 this selection covers both tiles and the thumbnail, without a fixed thumbnail quota.

\subsection{Calibration and Inference}
\label{sec:m-where}

The origin attribution probe diagnoses reference dependence offline using ground-truth target regions.
It is distinct from the answer-prefix pointer probe used during inference.
We select the per-model frame share $\rho\in\{0,0.20,0.25,0.30\}$ on tune by mean accuracy at $1/9$ and $1/18$.
The selected share is $0.30$ for both Qwen models and zero for the others, consistent with the diagnostic analysis
(\cref{fig:decision}(b)).
The choice is not sensitive: one share of $0.30$ for all three models changes accuracy by at most $0.7$ points
in any cell (\suppshort{sec:exp-robust}).
Calibration uses labels; inference requires neither labels nor parameter updates.

At layer $K$, we remove unselected visual tokens and the pointer probe from the sequence and earlier KV caches,
then continue with the retained position ids.
The pruning layer is not tuned: we adopt the layer at which IVC-Prune prunes, $K=16$, $22$ and $18$ for
Qwen2.5-VL, Qwen3-VL and InternVL3.5, so that the two methods have the same prefill cost (\suppshort{tab:layer}).
The same selector also operates on downscaled images: FRAME-P + resize reduces the input to $\sqrt r N$ visual
tokens and retains a fraction $\sqrt r$ of them, giving $rN$ tokens overall.

\providecommand{\todo}[1]{\textcolor{red}{[#1]}}
\providecommand{\tbd}[1]{\textcolor{red}{[#1]}}

\section{Experiments}
\label{sec:exp}

\subsection{Experimental Setup}
\label{sec:exp-setup}

We evaluate on GRIP, a grounding benchmark with 4{,}597 expressions covering eight capabilities, and on the
standard test splits of RefCOCO, RefCOCO+ and RefCOCOg~\cite{yu2016modeling,mao2016generation,nagaraja2016modeling}.
GRIP draws on ten public datasets: the RefCOCO family, gRefCOCO, Ref-L4, Flickr30k Entities, DIOR-RSVG,
PACO, VisDrone and CrowdHuman.
Its eight capability axes cover scale, crowded scenes and distractors, attributes and parts, relations,
long expressions, no target, multiple targets and cross-domain grounding.
Samples are stratified without filtering by model predictions; source counts and construction details are in
\suppref{app:benchmark,tab:grip-sources}.
All design choices use its tune split; we report results on dev at retention ratios
$r\in\{1/3,2/9,1/9,1/18\}$ and confirm the two lowest ratios on a held-out split.
The splits share no expressions, although images can recur with different expressions.
Evaluation excluding images shared with tune or the standard test sets gives the same conclusions
(\suppshort{app:benchmark,app:split-overlap}).

We compare FRAME-P with eleven training-free methods on Qwen2.5-VL-7B, Qwen3-VL-8B and InternVL3.5-8B.
Each baseline uses its official code and configuration, with the model's official grounding prompt and greedy decoding.
Random selection, a uniform grid and image downscaling (resize) provide simple references.
We match the visual-token budget $B=\lceil rN\rceil$; entries that exceed it are marked in \cref{tab:main-dev}.
Accuracy is measured by Acc@0.5, matching the first predicted box to the best-matching target.
We assess differences against the strongest in-budget official method using paired bootstrap 95\% confidence
intervals; full statistical results are provided in the supplement.

\begin{figure}[!b]
  \centering
  \includegraphics[width=\linewidth]{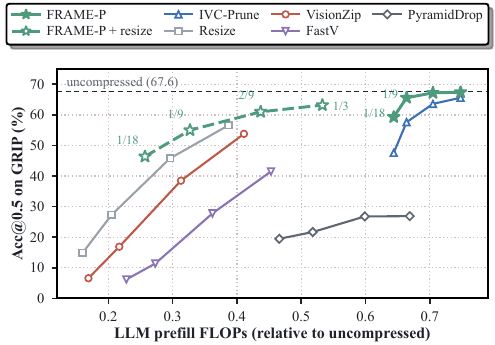}
  \caption{Accuracy--compute tradeoff on Qwen2.5-VL-7B (GRIP dev).
  Cost is LLM prefill FLOPs relative to the uncompressed model; each curve varies the token budget.
  Labels on the FRAME-P curves denote the retention ratio $r$. Measured latency is reported in
  \suppref{tab:eff}.}
  \label{fig:efficiency}
\end{figure}

\begin{table*}[t]
  \centering
  \caption{\textbf{Comparison with existing methods on GRIP dev} (Acc@0.5, \%) at four retention ratios; the
  uncompressed accuracy is given in parentheses.
  Bold and underlined values denote the best and second-best results in each
  column; FRAME-P is significantly better than the best official method in every column.
  $^\dagger$: over budget, not ranked.
  --: not available (\suppshort{app:more-experiments}).}
  \label{tab:main-dev}
  \PaperTableSetup
  \footnotesize
  \renewcommand{\arraystretch}{1.0}
  \setlength{\aboverulesep}{0.35ex}
  \setlength{\belowrulesep}{0.4ex}
  \setlength{\tabcolsep}{2.5pt}
  \begin{tabularx}{\textwidth}{@{}lYYHHYYHHYYHH@{}}
  \toprule
    \PaperTableHeader
   & \multicolumn{4}{c}{\bfseries Qwen2.5-VL-7B (67.6)} & \multicolumn{4}{c}{\bfseries Qwen3-VL-8B (73.5)} & \multicolumn{4}{c}{\bfseries InternVL3.5-8B (69.1)} \\
  \cmidrule(lr){2-5} \cmidrule(lr){6-9} \cmidrule(lr){10-13}
    \PaperTableHeader
  {\bfseries\boldmath Method} & {\bfseries\boldmath $1/3$} & {\bfseries\boldmath $2/9$} & {\bfseries\boldmath $1/9$} & {\bfseries\boldmath $1/18$} & {\bfseries\boldmath $1/3$} & {\bfseries\boldmath $2/9$} & {\bfseries\boldmath $1/9$} & {\bfseries\boldmath $1/18$} & {\bfseries\boldmath $1/3$} & {\bfseries\boldmath $2/9$} & {\bfseries\boldmath $1/9$} & {\bfseries\boldmath $1/18$} \\
  \midrule
  Random & 47.6 & 33.1 & 12.6 & 4.1 & 53.0 & 41.0 & 22.5 & 14.0 & 57.3 & 47.8 & 29.8 & 18.0 \\
  Grid & 51.7 & 38.6 & 18.5 & 10.4 & 60.9 & 52.6 & 31.6 & 13.9 & 59.4 & 52.0 & 36.1 & 18.8 \\
  Resize & 56.6 & 45.8 & 27.3 & 14.9 & 69.2 & 66.2 & 55.9 & 37.5 & 64.9 & \underline{64.5} & \underline{64.5} & 64.5$^\dagger$ \\
  \midrule
  VisionZip~\cite{yang2024visionzip}\venue{CVPR'25} & 53.8 & 38.5 & 16.9 & 6.6 & 64.9 & 55.8 & 29.0 & 11.2 & 57.3 & 47.1 & 26.9 & 13.2 \\
  VisPruner~\cite{zhang2025vispruner}\venue{ICCV'25} & 53.5 & 38.4 & 17.9 & 6.9 & 62.9 & 52.5 & 28.4 & 14.0 & 57.6 & 46.6 & 26.0 & 14.4 \\
  DivPrune~\cite{alvar2025divprune}\venue{CVPR'25} & 53.1 & 40.6 & 19.8 & 9.1 & 59.5 & 48.0 & 24.6 & 11.5 & 57.7 & 50.7 & 32.6 & 17.7 \\
  CDPruner~\cite{zhang2025cdpruner}\venue{NeurIPS'25} & 47.1 & 35.2 & 17.7 & 8.5 & 51.8 & 40.3 & 19.0 & 10.4 & 47.7 & 36.7 & 21.6 & 14.1 \\
  N\"{u}wa~\cite{huang2026nuwa}\venue{ICLR'26} & 64.1 & 57.3 & 49.2 & 36.8 & -- & -- & -- & -- & -- & -- & -- & -- \\
  \midrule
  FastV~\cite{chen2024image}\venue{ECCV'24} & 41.5 & 27.8 & 11.4 & 6.2 & 57.9 & 46.9 & 27.6 & 10.8 & \underline{65.7} & 63.3 & 56.0 & \underline{37.4} \\
  SparseVLM~\cite{zhang2024sparsevlm}\venue{ICML'25} & 17.1 & 19.9 & 6.5 & -- & 16.7 & 13.5 & 9.3 & -- & 28.8 & 15.1 & 3.8 & -- \\
  PyramidDrop~\cite{xing2025pyramiddrop}\venue{CVPR'25} & 26.9 & 26.8 & 21.7 & 19.5 & 17.4 & 19.4 & 18.3 & 16.4 & 52.8 & 48.5 & 41.2 & 34.2 \\
  DART~\cite{wen2025stop}\venue{EMNLP'25} & 42.4 & 22.0 & 6.3 & 2.2 & 46.5 & 29.4 & 11.3 & 7.0 & 55.0 & 45.7 & 26.6 & 15.9 \\
  S$^2$Prune~\cite{jia2026s2prune}\venue{arXiv'26} & 46.3 & 29.7 & 10.7 & 3.3 & 47.0 & 36.6 & 19.1 & 11.7 & -- & -- & -- & -- \\
  IVC-Prune~\cite{sun2026ivcprune}\venue{ICLR'26} & \underline{65.6} & \underline{63.6} & \underline{57.6} & \underline{47.6} & \underline{70.9} & \underline{67.7} & \underline{59.6} & \underline{51.1} & 65.5 & 60.8 & 48.3 & 36.5 \\
  \midrule
  \PaperTableOurs
  \textbf{FRAME-P (ours)} & \tbest{67.4} & \tbest{67.2} & \tbest{65.6} & \tbest{59.3} & \tbest{73.5} & \tbest{72.6} & \tbest{68.9} & \tbest{62.0} & \tbest{68.8} & \tbest{68.4} & \tbest{67.4} & \tbest{63.8} \\
  \bottomrule
  \end{tabularx}
\end{table*}

\subsection{Main Results}
\label{sec:exp-main}

FRAME-P achieves the highest in-budget accuracy across all models and retention ratios on GRIP dev
(\cref{tab:main-dev}).
The advantage over the strongest official method also holds on the held-out split, with all comparisons
remaining significant after Holm correction (\suppshort{tab:main-heldout}).
At moderate compression, FRAME-P retains nearly all of the uncompressed accuracy.
Its advantage grows as the budget decreases: on Qwen2.5-VL, the margin over IVC-Prune increases from $8.0$
percentage points at $1/9$ to $11.7$ at $1/18$, with the same trend on Qwen3-VL.

The strongest alternative varies across models, but FRAME-P remains effective in each case.
On InternVL3.5, it outperforms FastV by $26.4$ points at $1/18$; resize is competitive but exceeds that token budget.
The gains also extend across the capabilities in GRIP, with significant improvements in most held-out
comparisons and no significant regressions (\suppshort{sec:exp-capability}).
Set-level evaluation of multiple targets, no-target results and qualitative examples are in
\suppref{tab:g1-multibox,tab:refusal,fig:qual}.
Additional experiments on GLM-4.6V and MiMo-VL further demonstrate FRAME-P's generalizability, including cases where the probe allocates the entire budget to target evidence (\cref{tab:newmodels}.) 

\begin{table}[t]
  \centering
  \caption{Additional VLMs on GRIP dev (Acc@0.5, \%; full accuracy in parentheses).
  FRAME-P uses $\rho=0$ on both models. Ranking marks follow \cref{tab:main-dev}.
  Model settings are in \suppref{app:newmodels}.}
  \label{tab:newmodels}
  \PaperTableSetup
  \footnotesize
  \renewcommand{\arraystretch}{1.0}
  \setlength{\aboverulesep}{0.35ex}
  \setlength{\belowrulesep}{0.4ex}
  \setlength{\tabcolsep}{1.5pt}
  \begin{tabularx}{\columnwidth}{@{}lYYYYYYYY@{}}
    \toprule
    \PaperTableHeader
    & \multicolumn{4}{c}{\bfseries GLM-4.6V (72.5)} & \multicolumn{4}{c}{\bfseries MiMo-VL (64.3)} \\
    \cmidrule(lr){2-5} \cmidrule(l){6-9}
    \PaperTableHeader
    {\bfseries Method} & {\bfseries\boldmath $1/3$} & {\bfseries\boldmath $2/9$} & {\bfseries\boldmath $1/9$} &
      {\bfseries\boldmath $1/18$} & {\bfseries\boldmath $1/3$} & {\bfseries\boldmath $2/9$} &
      {\bfseries\boldmath $1/9$} & {\bfseries\boldmath $1/18$} \\
    \midrule
    Random & 56.3 & 50.2 & 39.9 & 25.4 & 50.8 & 43.2 & 24.8 & 10.2 \\
    Resize & 69.7 & 67.3 & 52.8 & 32.9 & 51.2 & 43.8 & 24.7 & 12.8 \\
    VisionZip & 60.5 & 41.7 & 20.4 & 9.8 & 53.6 & 44.2 & 21.1 & 5.4 \\
    DivPrune & 54.7 & 39.3 & 24.6 & 17.1 & 50.5 & 41.2 & 23.4 & 9.2 \\
    FastV & 46.0 & 27.6 & 13.5 & 10.2 & 45.2 & 32.3 & 15.0 & 5.7 \\
    PyramidDrop & 70.5 & 69.0 & \underline{65.4} & \underline{59.1} & 59.4 & 54.1 &
      44.0 & 35.5 \\
    IVC-Prune & \underline{71.5} & \underline{70.0} & 63.2 & 58.4 & \underline{61.4} & \underline{58.8} &
      \underline{51.3} & \underline{35.9} \\
    \midrule
    \PaperTableOurs
    \textbf{FRAME-P} & \tbest{72.4} & \tbest{71.8} & \tbest{72.0} & \tbest{71.5} & \tbest{62.5} & \tbest{60.9} &
      \tbest{53.3} & \tbest{44.7} \\
    \bottomrule
  \end{tabularx}
\end{table}

\subsection{Results on Standard Benchmarks}
\label{sec:exp-std}

The configuration selected on GRIP transfers to the RefCOCO family without further tuning.
\Cref{tab:std} reports the individual test splits for Qwen2.5-VL.
At $1/9$, FRAME-P improves the average accuracy from $74.4\%$ with IVC-Prune to $81.1\%$, retaining about $95\%$
of the uncompressed performance.
On Qwen2.5-VL, FRAME-P outperforms IVC-Prune on every split at both budgets, with a larger average margin under stronger compression.

Average accuracy also improves on Qwen3-VL and InternVL3.5.
Full results and a breakdown by target size are provided in the supplementary material.

\begin{table}[t]
  \centering
  \caption{RefCOCO-family accuracy (\%) on Qwen2.5-VL-7B with GRIP-tuned settings.
  Avg: mean of five splits; RefCOCOg: umd. Ranking marks follow \cref{tab:main-dev}.
  Full results for the other models are provided in the supplementary material.}
  \label{tab:std}
  \PaperTableSetup
  \footnotesize
  \renewcommand{\arraystretch}{1.0}
  \setlength{\tabcolsep}{2pt}
  \setlength{\aboverulesep}{0.35ex}
  \setlength{\belowrulesep}{0.4ex}
  \begin{tabularx}{\columnwidth}{@{}lYYYYcH@{}}
    \toprule
    & \multicolumn{2}{c}{RefCOCO} & \multicolumn{2}{c}{RefCOCO+} & \multicolumn{1}{c}{RefCOCOg} & \\
    \cmidrule(lr){2-3} \cmidrule(lr){4-5} \cmidrule(lr){6-6}
    Method & testA & testB & testA & testB & test & Avg \\
    \midrule
    Full model & 92.2 & 85.4 & 88.0 & 75.3 & 86.4 & 85.5 \\
    \midrule
    \multicolumn{7}{c}{Retain $1/9$ of visual tokens} \\
    \midrule
    FastV & 12.8 & 16.3 & 11.8 & 12.3 & 14.0 & 13.4 \\
    VisionZip & 31.0 & 24.7 & 26.7 & 20.7 & 24.4 & 25.5 \\
    DivPrune & 36.6 & 26.2 & 33.2 & 21.9 & 27.7 & 29.1 \\
    Resize & 42.5 & 37.8 & 36.2 & 31.5 & 39.2 & 37.5 \\
    N\"uwa & 74.0 & 68.3 & 64.8 & 56.1 & 69.4 & 66.5 \\
    IVC-Prune & \underline{83.5} & \underline{75.5} & \underline{77.1} & \underline{61.7} & \underline{74.2} & \underline{74.4} \\
    \PaperTableOurs
    \textbf{FRAME-P} & \tbest{89.2} & \tbest{80.9} & \tbest{82.5} & \tbest{69.0} & \tbest{83.9} & \tbest{81.1} \\
    \midrule
    \multicolumn{7}{c}{Retain $1/18$ of visual tokens} \\
    \midrule
    FastV & 8.6 & 6.8 & 7.5 & 5.0 & 8.1 & 7.2 \\
    VisionZip & 8.5 & 10.4 & 7.1 & 8.3 & 8.6 & 8.6 \\
    DivPrune & 13.9 & 10.6 & 12.1 & 8.8 & 11.6 & 11.4 \\
    Resize & 26.6 & 20.3 & 22.1 & 17.1 & 22.2 & 21.7 \\
    N\"uwa & 56.0 & 55.9 & 45.0 & 42.2 & 53.9 & 50.6 \\
    IVC-Prune & \underline{72.8} & \underline{65.0} & \underline{65.2} & \underline{50.5} & \underline{60.2} & \underline{62.7} \\
    \PaperTableOurs
    \textbf{FRAME-P} & \tbest{81.5} & \tbest{73.0} & \tbest{71.7} & \tbest{58.9} & \tbest{75.8} & \tbest{72.2} \\
    \bottomrule
  \end{tabularx}
\end{table}

The same configuration also preserves general understanding on MMMU~\cite{yue2024mmmu},
ScienceQA~\cite{lu2022scienceqa}, MME~\cite{fu2023mme}, MMBench~\cite{liu2024mmbench} and
POPE~\cite{li2023pope} (\cref{tab:general-vqa}).
At $1/9$, FRAME-P is at most $0.4$ points below the full model on the accuracy benchmarks, keeps $99\%$ of the MME
score, and is best or tied-best on four of the five benchmarks.
At $1/18$ it stays within $1.1$ points, with IVC-Prune ahead by at most $0.5$ points on four benchmarks; all other
methods are lower throughout.

\begin{table}[t]
  \centering
  \caption{Additional standard benchmarks on Qwen2.5-VL. MMMU and ScienceQA: accuracy (\%);
  MMBench: circular accuracy (\%); POPE: overall F1 (\%); MME: perception plus cognition score.
  $^\dagger$: over budget.}
  \label{tab:general-vqa}
  \PaperTableSetup
  \footnotesize
  \renewcommand{\arraystretch}{1.0}
  \setlength{\tabcolsep}{2pt}
  \setlength{\aboverulesep}{0.35ex}
  \setlength{\belowrulesep}{0.4ex}
  \begin{tabularx}{\columnwidth}{@{}lYYYYY@{}}
    \toprule
    Method & MMMU & ScienceQA & MME & MMBench & POPE \\
    \midrule
    Full model & 51.89 & 87.36 & 2338.16 & 83.51 & 86.58 \\
    \midrule
    \multicolumn{6}{c}{Retain $1/9$ of visual tokens} \\
    \midrule
    FastV & 42.56 & 77.84 & 1511.49 & 56.36 & 70.51 \\
    VisionZip & 46.89 & 82.85 & 1861.62 & 77.41 & 79.58 \\
    DivPrune & 47.00 & 82.45 & 1968.55 & 76.29 & 79.05 \\
    Resize & 50.44 & 84.38 & 2151.71 & 79.04 & 77.47 \\
    N\"uwa & 49.22 & 86.22 & 2220.36 & \underline{82.13} & 85.58 \\
    IVC-Prune & \underline{50.89} & \textbf{87.75} & \underline{2305.77} & \textbf{83.16} & \underline{87.11} \\
    \PaperTableOurs
    \textbf{FRAME-P} & \textbf{51.78} & \underline{87.06} & \textbf{2315.68} & \textbf{83.16} & \textbf{87.19} \\
    \midrule
    \multicolumn{6}{c}{Retain $1/18$ of visual tokens} \\
    \midrule
    FastV & 40.56 & 74.32 & 1085.19 & 40.29 & 41.96 \\
    VisionZip & 45.22 & 80.12 & 1572.35 & 71.05 & 71.75 \\
    DivPrune & 45.33 & 79.77 & 1749.60 & 68.73 & 71.89 \\
    Resize & 47.22 & 82.25 & 1978.86 & 74.66$^\dagger$ & 73.04 \\
    N\"uwa & 48.89 & 86.22 & 2136.56 & 80.76 & 84.89 \\
    IVC-Prune & \textbf{51.22} & \textbf{87.90} & \underline{2283.57} & \textbf{83.16} & \textbf{87.29} \\
    \PaperTableOurs
    \textbf{FRAME-P} & \underline{50.78} & \underline{87.41} & \textbf{2286.24} & \underline{82.99} & \underline{87.13} \\
    \bottomrule
  \end{tabularx}
\end{table}

\subsection{Ablation Study}
\label{sec:exp-design}

\Cref{tab:abl22} compares the pointer and frame at fixed pruning layers and token budgets.
FRAME-base uses neither component and was fixed before tuning; its advantage over the official baselines is
already present in the point estimates (\suppshort{tab:ablation}).
The pointer provides the larger gain on Qwen2.5-VL, whereas the frame contributes more on Qwen3-VL at $1/9$,
improving accuracy by about six points with or without the pointer.
At $1/18$ it adds $1.2$ points on top of the pointer, consistent with the small tune gain averaged over the two
budgets in \cref{fig:decision}(b).
Combining both components gives the best result on both Qwen models.
On InternVL3.5, the pointer mixture improves over FRAME-base, while a thumbnail quota changes accuracy by
less than $1.5$ points in either direction. We keep the no-quota configuration selected on tune
rather than choosing from dev results.

The choice and coverage of the reference also matter.
Restricting the frame to one end of row~0 hurts Qwen3-VL, consistent with its use of that row for horizontal
localization.
On Qwen3-VL, replacing row~0 with other borders or IVC-Prune's coordinate tokens also reduces accuracy.
Renumbering the retained position ids
causes the largest degradation (\suppshort{tab:design-alt}).
These controls support preserving the model's reference and its original positions.

\begin{table}[t]
  \centering
  \caption{Component ablation on GRIP dev (Acc@0.5, \%). Enabled frames use $\rho=0.30$
  (row~0 for Qwen; thumbnail for InternVL). Bold and underlined values indicate the highest and second-highest accuracy in each column;
  shading marks the configuration selected on tune.}
  \label{tab:abl22}
  \PaperTableSetup
  \footnotesize
  \renewcommand{\arraystretch}{1.0}
  \setlength{\aboverulesep}{0.35ex}
  \setlength{\belowrulesep}{0.4ex}
  \setlength{\tabcolsep}{2pt}
  \begin{tabularx}{\columnwidth}{@{}ccYYYYYY@{}}
    \toprule
    & & \multicolumn{2}{c}{Qwen2.5-VL} & \multicolumn{2}{c}{Qwen3-VL} & \multicolumn{2}{c}{InternVL3.5} \\
    \cmidrule(lr){3-4} \cmidrule(lr){5-6} \cmidrule(l){7-8}
    Pointer & Frame & $1/9$ & $1/18$ & $1/9$ & $1/18$ & $1/9$ & $1/18$ \\
    \midrule
    \xmark & \xmark & 59.6 & 50.0 & 60.9 & 57.5 & 65.9 & 61.6 \\
    \cmark & \xmark & \underline{63.5} & \underline{57.1} & 63.0 & 60.8 & \cellcolor{oursrow}\textbf{67.4} & \cellcolor{oursrow}\underline{63.8} \\
    \xmark & \cmark & 58.5 & 50.3 & \underline{66.8} & \underline{61.4} & 65.5 & 63.0 \\
    \cmark & \cmark & \cellcolor{oursrow}\textbf{65.6} & \cellcolor{oursrow}\textbf{59.3} & \cellcolor{oursrow}\textbf{68.9} & \cellcolor{oursrow}\textbf{62.0} & \underline{66.7} & \textbf{64.3} \\
    \bottomrule
  \end{tabularx}
\end{table}

\subsection{Efficiency Analysis}
\label{sec:exp-eff}

Pruning at a middle layer preserves useful context but incurs more prefill computation than pruning before the
language model.
\Cref{fig:efficiency} shows this accuracy--compute tradeoff on Qwen2.5-VL.
Pruning earlier is not an alternative: moving $K$ from $16$ to $12$ or $8$ lowers accuracy at $1/9$ from
$65.6\%$ to $44.5\%$ and $19.2\%$ (\suppshort{tab:layer}).
FRAME-P + resize applies the same selector to a downscaled image to reduce this cost.
At all four budgets, this variant is more accurate than every tested method with equal or lower LLM prefill cost.
The matched-compute advantage is model-dependent; results on the other architectures are reported in
\suppref{app:efficiency,tab:eff-full}.

We also measure latency on a single RTX PRO 6000 GPU with batch size one (\suppshort{app:efficiency,tab:eff}).
On Qwen2.5-VL at $1344\times1344$ resolution and $r=1/9$, FRAME-P reduces time to first token from $366$ to
$273$\,ms and gives a $1.12\times$ end-to-end speedup.
The gains at native resolution are smaller because box decoding dominates latency.

\section{Conclusion}
\label{sec:conclusion}

We study why visual token compression hurts grounding much more than question answering.
A box is predicted as the position of the target measured from the origin of the image, and in a VLM with rotary
positions the origin can reach the prediction only through three channels, of which compression can remove only
one.
An origin attribution probe locates the origin in five VLMs and shows that the channel is learned.
FRAME-P retains the grid origin where the attention of the model does not and locates the evidence with the token
about to write the first coordinate.
FRAME-P significantly outperforms the strongest official baseline in all 18 GRIP comparisons.
The GRIP-selected configuration also transfers to the RefCOCO family without further tuning, improving average
accuracy across the three VLMs.

\section*{LLM Usage Statement}
During the preparation of this work, OpenAI Codex was used to help refine author-produced text and research
materials, including language and presentation, related work and citations, code, experimental analysis, figures,
and data-related materials. It also helped clarify the presentation of the authors' research ideas,
hypotheses, claims, and conclusions. The authors take full responsibility for all submitted content.

{\small
  \bibliographystyle{ieeenat_fullname}
  \bibliography{reference}
}

\clearpage
\appendix
\counterwithin{table}{section}
\counterwithin{figure}{section}
\counterwithin{algorithm}{section}
\ifdefined\stdQaFrameN\else\newcommand{\stdQaFrameN}{81.1}
\newcommand{\stdQaRetN}{95}
\newcommand{\stdQaRefN}{74.4}
\newcommand{\stdQaRefNameN}{IVC-Prune}
\newcommand{\stdQaGainN}{+7.1}
\newcommand{\stdQaLoN}{+6.7}
\newcommand{\stdQaHiN}{+7.5}
\newcommand{\stdQaNoTuneN}{+7.1}
\newcommand{\stdQaSigN}{all five}
\newcommand{\stdQaOgN}{+9.7}
\newcommand{\stdQaFrameE}{72.2}
\newcommand{\stdQaRetE}{84}
\newcommand{\stdQaRefE}{62.7}
\newcommand{\stdQaRefNameE}{IVC-Prune}
\newcommand{\stdQaGainE}{+10.2}
\newcommand{\stdQaLoE}{+9.7}
\newcommand{\stdQaHiE}{+10.8}
\newcommand{\stdQaNoTuneE}{+10.2}
\newcommand{\stdQaSigE}{all five}
\newcommand{\stdQaOgE}{+15.6}
\newcommand{\stdQaNone}{85.5}
\newcommand{\stdQbFrameN}{84.6}
\newcommand{\stdQbRetN}{96}
\newcommand{\stdQbRefN}{81.4}
\newcommand{\stdQbRefNameN}{IVC-Prune}
\newcommand{\stdQbGainN}{+3.6}
\newcommand{\stdQbLoN}{+3.2}
\newcommand{\stdQbHiN}{+4.0}
\newcommand{\stdQbNoTuneN}{+3.6}
\newcommand{\stdQbSigN}{all five}
\newcommand{\stdQbOgN}{+5.7}
\newcommand{\stdQbFrameE}{75.9}
\newcommand{\stdQbRetE}{86}
\newcommand{\stdQbRefE}{74.5}
\newcommand{\stdQbRefNameE}{IVC-Prune}
\newcommand{\stdQbGainE}{+2.0}
\newcommand{\stdQbLoE}{+1.5}
\newcommand{\stdQbHiE}{+2.5}
\newcommand{\stdQbNoTuneE}{+1.9}
\newcommand{\stdQbSigE}{two of the five}
\newcommand{\stdQbOgE}{+6.0}
\newcommand{\stdQbNone}{88.3}
\newcommand{\stdQcFrameN}{88.2}
\newcommand{\stdQcRetN}{98}
\newcommand{\stdQcRefN}{86.9}
\newcommand{\stdQcRefNameN}{resize}
\newcommand{\stdQcGainN}{+1.4}
\newcommand{\stdQcLoN}{+1.1}
\newcommand{\stdQcHiN}{+1.8}
\newcommand{\stdQcNoTuneN}{+1.5}
\newcommand{\stdQcSigN}{three of the five}
\newcommand{\stdQcOgN}{+2.2}
\newcommand{\stdQcNone}{89.6}
\newcommand{\stdQbBigCut}{22.5}
\newcommand{\stdQbBigGap}{9.6}
\newcommand{\stdQbBigSmaller}{95}
\newcommand{\stdQbSmallGain}{10.4}
\newcommand{\stdQaBigGain}{8.2}
\fi
\providecommand{\mV}{\mathcal{V}}
\providecommand{\mS}{\mathcal{S}}
\providecommand{\mT}{\mathcal{T}}
\providecommand{\mF}{\mathcal{R}}
\providecommand{\mE}{\mathcal{E}}
\providecommand{\mQ}{\mathcal{Q}}

\captionsetup[table]{position=top,skip=4pt}
\captionsetup[figure]{skip=4pt}
\newcommand{\SuppTabBase}{%
  \centering\PaperTableSetup\footnotesize
  \renewcommand{\arraystretch}{1.0}%
  \setlength{\aboverulesep}{0.35ex}\setlength{\belowrulesep}{0.4ex}}
\newcommand{\SuppTabWide}{\SuppTabBase\setlength{\tabcolsep}{2.5pt}}
\newcommand{\SuppTabCol}{\SuppTabBase\setlength{\tabcolsep}{2pt}}
\newcommand{\SuppBand}[2]{\midrule\multicolumn{#1}{c}{#2}\\\midrule}
\newcommand{\SuppPanel}[2]{\multicolumn{#1}{@{}l}{#2}\\}
\renewcommand{\tsecond}[1]{\underline{#1}}
\renewcommand{\tthird}[1]{#1}
\setcounter{topnumber}{3}\setcounter{dbltopnumber}{2}\setcounter{totalnumber}{5}
\renewcommand{\topfraction}{0.95}\renewcommand{\dbltopfraction}{0.95}\renewcommand{\textfraction}{0.05}
\renewcommand{\floatpagefraction}{0.7}\renewcommand{\dblfloatpagefraction}{0.7}
\makeatletter
\setlength{\@fptop}{0pt}\setlength{\@fpsep}{12pt plus 2pt}\setlength{\@fpbot}{0pt plus 1fil}
\setlength{\@dblfptop}{0pt}\setlength{\@dblfpsep}{12pt plus 2pt}\setlength{\@dblfpbot}{0pt plus 1fil}
\makeatother
\setlength{\floatsep}{10pt plus 2pt minus 2pt}\setlength{\dblfloatsep}{10pt plus 2pt minus 2pt}
\setlength{\textfloatsep}{12pt plus 2pt minus 2pt}\setlength{\dbltextfloatsep}{12pt plus 2pt minus 2pt}

\makeatletter
\newcommand{\SuppFloatBarrier}{\par\begingroup\let\@elt\relax
  \edef\@tempa{\@botlist\@deferlist\@dbldeferlist}%
  \ifx\@tempa\@empty\endgroup\else\endgroup\clearpage\fi}
\makeatother

\section{Benchmarks and Evaluation}
\label{app:benchmark}

\subsection{GRIP Construction and Splits}
\begin{figure}[t]
  \centering
  \includegraphics[width=\linewidth]{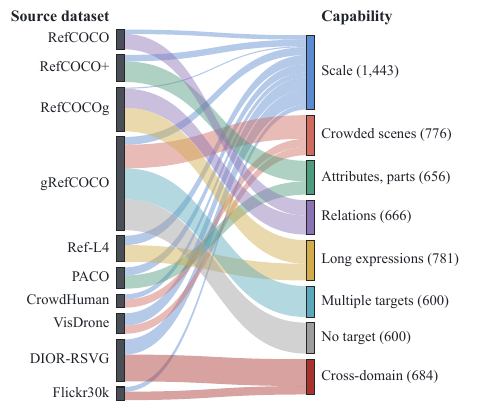}
  \caption{\textbf{Composition of GRIP.} Each band links a source dataset to a capability; band width is the number
  of expressions, with capability totals in parentheses.}
  \label{fig:grip}
\end{figure}

GRIP contains 4,597 expressions on about 3.8K images drawn from ten public datasets
(\cref{tab:grip-datasets,fig:grip}); a sample can count for more than one capability axis. Within each axis, a fixed-seed sampler draws round-robin over cells
defined by dataset, target size, number of distractors and expression length; duplicates across axes are removed, and
no model prediction is used during sampling. CrowdHuman, VisDrone and PACO provide boxes but no referring expressions.
For these datasets, a positional or part template is kept only if it identifies a single annotated instance of the
class.

We split GRIP into dev (1,378 expressions) and test, stratified by primary capability and object size, then draw 600
tune expressions from test and hold out the remaining 2,619. Dev and held-out contain 1,198 and 2,199 expressions with
a target, respectively, and every design choice is made on tune. By target size, GRIP contains 625 tiny, 1,054 small,
1,218 medium and 1,100 large targets, plus 600 no-target expressions. We will release the sample IDs, annotations and
conversion scripts; the images are those of the source datasets.

\subsection{Source Datasets}
\label{app:datasets}
\Cref{tab:grip-datasets} describes the ten sources, the number of samples each one contributes and the capability
axes it contributes to.
The RefCOCO family provides everyday scenes with human-written expressions; Ref-L4 and RefCOCOg supply the long
expressions, PACO the part and attribute queries, and gRefCOCO all multi-target and no-target expressions.
CrowdHuman and VisDrone add dense scenes with many instances of one class, and DIOR-RSVG and Flickr30k Entities move
away from COCO images to remote sensing and web photographs.
The scale axis draws from all ten sources, so that small and large targets are not tied to one image domain.

\begin{table*}[t]
\caption{\textbf{Source datasets of GRIP.} Content of each source, its number of samples and the capability axes it
contributes to; the samples per capability axis are given in \cref{fig:grip}.}
\label{tab:grip-datasets}\label{tab:grip-sources}
\SuppTabWide
\begin{tabularx}{\textwidth}{@{}l>{\raggedright\arraybackslash}Xr>{\raggedright\arraybackslash}p{0.27\linewidth}@{}}
\toprule
\textbf{Source} & \textbf{Content} & \textbf{Samples} & \textbf{Axes in GRIP} \\
\midrule
RefCOCO~\cite{yu2016modeling} & Short expressions on MS-COCO images, collected in an interactive game~\cite{kazemzadeh2014referitgame}; location words are frequent & 305 & Scale, relations \\
RefCOCO+~\cite{yu2016modeling} & Same images and protocol, with absolute location words disallowed, so expressions rely on appearance & 399 & Scale, attributes and parts \\
RefCOCOg~\cite{mao2016generation} & Longer, sentence-level expressions on MS-COCO images, written without the game setting & 573 & Scale, relations, long expressions \\
gRefCOCO~\cite{liu2023gres} & Generalized expressions on MS-COCO images that refer to several objects or to none & 1{,}658 & Scale, crowded scenes, multiple targets, no target \\
Ref-L4~\cite{chen2024refl4} & Long, detailed expressions with a large vocabulary & 324 & Scale, long expressions \\
PACO~\cite{ramanathan2023paco} & Objects with annotated parts and attributes; expressions from part templates & 257 & Scale, attributes and parts \\
CrowdHuman~\cite{shao2018crowdhuman} & Crowded street scenes with heavily occluded people; expressions from positional templates & 159 & Scale, crowded scenes \\
VisDrone~\cite{zhu2021visdrone} & Drone images of traffic scenes with many small objects; expressions from positional templates & 238 & Scale, crowded scenes \\
DIOR-RSVG~\cite{zhan2023rsvg} & Referring expressions on remote-sensing images & 520 & Scale, cross-domain \\
Flickr30k Entities~\cite{plummer2015flickr30k} & Caption phrases linked to boxes on web photographs & 164 & Scale, cross-domain \\
\midrule
\textbf{Total} & & \textbf{4{,}597} & \\
\bottomrule
\end{tabularx}
\end{table*}

\subsection{Split Overlap}
\label{app:split-overlap}
The GRIP splits share no expression, but some images: 102 between tune and dev, 152 between tune and held-out, and
314 between dev and held-out. The standard grounding test sets share 214 images and 120 expressions with tune.
Re-selecting the frame share on the 294 tune images that appear in no other split gives the same choice on all five
models, and on this subset the three nonzero shares differ by at most 0.7 points.

After excluding images shared with tune or the standard test sets, the gains at the two lowest retention ratios
are unchanged or larger on the remaining 668 dev and 1,220 held-out expressions with a target. With image-level
resampling, 17 of the 18 comparisons remain significant. The exception is Qwen2.5-VL at $1/3$ on dev.
On the full set, image-level resampling supports all 18 comparisons.

\subsection{Evaluation Protocol}
\label{app:more-experiments}

\Cref{tab:supp-protocol} lists the evaluation set and the reported metric of each benchmark; the five general
vision-language benchmarks are evaluated on Qwen2.5-VL only (\cref{tab:general-vqa-full}).
Grounding uses each model's grounding prompt with greedy decoding, and Acc@0.5 scores the first predicted box against
the best-matching target. We use paired bootstrap resampling to estimate uncertainty and exact McNemar tests with Holm correction
for the 12 dev and six held-out comparisons. Multi-target and no-target scores are defined together
with their results in \cref{tab:g1-multibox,tab:refusal}.

\begin{table}[t]
\caption{\textbf{Evaluation sets and reported metrics.}}
\label{tab:supp-protocol}
\SuppTabCol
\begin{tabularx}{\linewidth}{@{}l>{\raggedright\arraybackslash}X>{\raggedright\arraybackslash}p{0.25\linewidth}@{}}
\toprule
\textbf{Benchmark} & \textbf{Evaluation set or task} & \textbf{Metric} \\
\midrule
GRIP & Dev and held-out expressions & Acc@0.5, Acc@0.75, mIoU \\
RefCOCO, RefCOCO+ & testA and testB & Acc@0.5 \\
RefCOCOg & test (umd) & Acc@0.5 \\
\midrule
MMMU & Multidisciplinary visual reasoning & Accuracy \\
ScienceQA & Science question answering & Accuracy \\
MME & Perception and cognition & Summed score \\
MMBench & Multiple-choice visual QA & Circular accuracy \\
POPE & Object presence questions & Overall F1 \\
\bottomrule
\end{tabularx}
\end{table}

The visual-token budget is $B=\lceil rN\rceil$, where $N$ is the number of visual tokens at the original resolution;
configurations that exceed this budget by more than 2\% on average are excluded from the ranking.
When a baseline's official settings do not specify whether kept tokens retain their original position IDs or are
renumbered, we run both variants and report the stronger one. SparseVLM uses its released budget settings, which have
no $1/18$ entry. S$^2$Prune has no official InternVL code; on InternVL3.5 we apply it to the tiled input with our
own adaptation.

\subsection{Prompts, Decoding and Scoring}
\label{app:prompts}
\textbf{Prompts.}
Every model is queried with the grounding prompt of its official release, listed in \cref{tab:prompts}; the chat template
of each model is used unchanged, and we add no instruction and no in-context example.
Expressions with exactly one target use the single-target prompt.
Expressions with several targets or with none use the multi-target prompt where the model has one, so that the model
can answer with several boxes or with no box.
MiMo-VL has no grounding prompt of its own and uses that of Qwen2.5-VL, whose model class it shares; MiMo-VL and
GLM-4.6V run with their thinking mode switched off.

\begin{table*}[t]
\caption{\textbf{Grounding prompts and output formats.} \textit{expr}: the referring expression. The multi-target
prompt is used for expressions with several targets or with none; Qwen3-VL uses the prompts of Qwen2.5-VL, and
GLM-4.6V has a single prompt.}
\label{tab:prompts}
\SuppTabWide
\begin{tabularx}{\textwidth}{@{}ll>{\raggedright\arraybackslash}X>{\raggedright\arraybackslash}p{0.22\linewidth}@{}}
\toprule
\textbf{Model} & \textbf{Targets} & \textbf{Prompt} & \textbf{Output format} \\
\midrule
Qwen2.5-VL, MiMo-VL & one &
  \texttt{Locate} \textit{expr}\texttt{, output its bbox coordinates using JSON format.} &
  JSON list of \texttt{bbox\_2d} entries; pixels of the resized image \\
 & several or none &
  \texttt{Locate every instance that belongs to the following categories: "}\textit{expr}\texttt{". Report bbox
  coordinates in JSON format.} & \\
\addlinespace[3pt]
Qwen3-VL & all & as Qwen2.5-VL & JSON list of \texttt{bbox\_2d} entries; $[0, 1000]$ \\
\addlinespace[3pt]
InternVL3.5 & one &
  \texttt{Please provide the bounding box coordinate of the region this sentence describes:
  <ref>}\textit{expr}\texttt{</ref>} &
  \texttt{<box>[[x1, y1, x2, y2]]</box>}; $[0, 1000]$ \\
 & several or none &
  \texttt{Please provide the bounding box coordinates of all regions this sentence describes:
  <ref>}\textit{expr}\texttt{</ref>. Output one <box>[[x1, y1, x2, y2]]</box> per instance, or 'None' if there is no
  such object.} & \\
\addlinespace[3pt]
GLM-4.6V & all &
  \texttt{Help me to locate} \textit{expr} \texttt{in the image and give me its bounding boxes.} &
  \texttt{<|begin\_of\_box|>} \texttt{[[x1, y1, x2, y2]]} \texttt{<|end\_of\_box|>}; $[0, 1000]$ \\
\bottomrule
\end{tabularx}
\end{table*}

\textbf{Decoding.}
All models decode greedily for at most 128 new tokens.
The Qwen models keep the repetition penalty of their official generation configuration.
Compression changes only the visual tokens: the prompt, the decoding rule and the parser are the same for the
uncompressed model and for every method.

\textbf{Parsing.}
Boxes are read from the answer in the model's own output format (\cref{tab:prompts}) and mapped to the pixel
coordinates of the original image: Qwen2.5-VL and MiMo-VL write pixels of the resized input image, the other three
models write integers in $[0, 1000]$ relative to the image.
Coordinates are clipped to the image, and an answer from which no box can be read counts as an answer with no box.

\textbf{Scores.}
Acc@$\tau$ is the share of expressions with a target for which the first predicted box has an IoU of at least $\tau$
with a target (the best-matching one when there are several); an answer with no box is a miss.
We report $\tau = 0.5$ as the main metric and $\tau = 0.75$ for tighter localization.
mIoU averages the same IoU over these expressions, with $0$ for an answer with no box.
N-acc is the share of no-target expressions answered with no box.
For expressions with several targets, the set-level scores match all predicted boxes one-to-one to the targets at
IoU $\geq 0.5$ and report F1 per expression and the share of expressions whose targets are all found
(\cref{tab:g1-multibox}).
The general vision-language benchmarks follow their standard protocols:
MMMU~\cite{yue2024mmmu} and ScienceQA~\cite{lu2022scienceqa} report accuracy on multiple-choice questions,
MME~\cite{fu2023mme} the sum of its perception and cognition scores, MMBench~\cite{liu2024mmbench} accuracy under
circular evaluation, in which a question counts only if it is answered correctly under every rotation of its options,
and POPE~\cite{li2023pope} the F1 score of yes/no questions about object presence.

\subsection{Model and Baseline Settings}
\label{app:nuwa}
\emph{Qwen2.5-VL}~\cite{bai2025qwen25vl} and \emph{Qwen3-VL}~\cite{qwen3vl} encode a single view of the image on an
$h \times w$ token grid and give token $(i, j)$ a multimodal rotary position (M-RoPE~\cite{wang2024qwen2vl}) built from
its row $i$ and column $j$; Qwen2.5-VL writes absolute pixel coordinates, Qwen3-VL relative coordinates in
$[0, 1000]$.
\emph{InternVL3.5}~\cite{wang2025internvl35} splits a high-resolution image into $T$ tiles of $16 \times 16$ tokens,
appends a $16 \times 16$ \emph{thumbnail} of the whole image, numbers all tokens with 1-D positions, and writes relative
coordinates in $[0, 1000]$.
For the origin analysis we add two single-view models with M-RoPE.
\emph{MiMo-VL}~\cite{mimovl} shares the model class of Qwen2.5-VL (vision encoder design, M-RoPE and absolute pixel
coordinates) but has its own language model and training.
\emph{GLM-4.6V}~\cite{glm46v} adds a learned absolute position embedding to its vision encoder, as Qwen3-VL does, and
writes relative coordinates in $[0, 1000]$.
In all five models, the language model encodes position only through rotary embeddings.

GLM-4.6V-Flash (10.3\,B parameters) runs with its official grounding prompt in non-thinking mode and writes boxes in
$[0, 1000]$. MiMo-VL-7B-RL uses the Qwen2.5-VL model class with its own 36-layer language model (the attention weights
of its vision encoder are within $2\%$ of Qwen2.5-VL's, whereas the MLP widths differ); it runs with Qwen2.5-VL's
grounding prompt and its own non-thinking switch and writes absolute pixel coordinates.
The official code of the compression methods supports neither model, so we use the ports validated on Qwen2.5-VL with
each model's own vision tower, rotary embedding and merger, as for Qwen3-VL.
FRAME-P prunes at the same relative depth as on the Qwen models ($K = 23$ of 40 layers on GLM-4.6V and $K = 22$ of 36
on MiMo-VL) with $\lambda = 0.75$, and builds the pointer probe from each model's own answer prefix (on GLM-4.6V, the
sentence that restates the expression, up to the opening of the box).
On GLM-4.6V, FastV's full attention maps at 40 layers do not fit in memory, so we recompute its single query row from
the input of its layer; the keep set is unchanged.

We evaluate N\"uwa~\cite{huang2026nuwa} on Qwen2.5-VL, which its released code supports.
At retention ratio $r$, the two stages retain fractions $r+0.2$ and $r/(r+0.2)$, respectively,
with three anchors per region.

\providecommand{\mN}{\mathcal{N}}

\section{Origin Attribution and Controls}
\label{app:more-findings}
\label{app:moved}

\subsection{Derivation}
\label{app:origin-theory}
\textbf{Setting.}
At layer $\ell$, the language model applies the rotary position embedding $R_{\theta}$ to its queries $Q$ and keys
$K$ and attends under the causal mask $M$:
\begin{equation}
  A^{(\ell)} = \operatorname{softmax}\!\Big( \tfrac{(R_{\theta} Q)(R_{\theta} K)^{\top}}{\sqrt{d}} + M \Big),
  \label{eq:attn-supp}
\end{equation}
averaged over heads unless stated otherwise; $A^{(\ell)}[q, i]$ is the attention that query row $q$ pays to visual token
$i$.
After pruning, each kept token either retains its original position id (\emph{gather}) or is renumbered
consecutively with the other kept tokens (\emph{reindex}).
Unless noted otherwise, all numbers in this section use gather.

To isolate \emph{which} tokens grounding needs, we pass hand-built keep sets through the same pruning pipeline.
Each set contains the target's tokens $\mT$ (those covered by the ground-truth box), a candidate reference set and
random filler up to the budget; its control replaces the candidate with the same number of random non-target tokens.
These sets use the annotation and serve as diagnostics only; no method in this paper uses ground truth.
Unless stated otherwise, the diagnostics use the 1{,}019 single-target samples of GRIP dev at the nominal budget
$r = 1/9$.

The input of the language model is a sequence of tokens $i$ with embeddings $e_i$ and position ids $p_i$
($p_i = (t_i, h_i, w_i)$ under M-RoPE, an integer under 1-D RoPE).
$\mV$ denotes the visual tokens and $\mN$ all other tokens (system, instruction and special tokens, and the generated
answer).
We write $y$ for the row coordinate of the centre of the predicted box, in token rows.
We make three assumptions.
(A1)~The language model uses position ids only in the rotary embedding of its attention,
$s_{ij} = q_i^{\top} R_{\theta}(p_j - p_i)\, k_j$ (\cref{eq:attn-supp}); it has no absolute position embedding, and its causal
mask is defined on sequence indices, not on position ids.
This holds for the five models we study: M-RoPE in Qwen2.5-VL and MiMo-VL, interleaved M-RoPE in Qwen3-VL, M-RoPE on
part of the head dimensions in GLM-4.6V, and 1-D RoPE in InternVL3.5.
(A2)~For a fixed prompt template, the embeddings $e_i$, $i \in \mN$, of the prompt do not depend on the image.
(A3)~For \cref{prop:sum} only: as a function of real-valued position offsets, the readout is differentiable at the
logit level (RoPE is defined for real positions).

\begin{proposition}[Translation invariance]
\label{prop:shift}
Under (A1), adding the same constant $c$ to the position ids of all tokens, with generated tokens continuing from the
shifted positions, leaves every logit unchanged.
\end{proposition}
\begin{proof}
$R_{\theta}$ is block-diagonal with $2 \times 2$ rotations, so $R_{\theta}(a)^{\top} R_{\theta}(b) = R_{\theta}(b - a)$ and
every attention score depends on $p_j - p_i$ only.
M-RoPE applies one such rotation per axis on disjoint frequency bands, so the statement holds for a shift of one axis.
By (A1) nothing else in the language model reads $p$.
\end{proof}

\begin{corollary}
\label{cor:outside}
Moving every visual token by $\delta$ is the same input as moving every token of $\mN$ by $-\delta$.
The ``all visual ids'' shift of the probe therefore measures the out-of-grid channel exactly.
\end{corollary}
\noindent
In the implementation the positions of generated tokens continue from the largest position id of the prompt.
The instruction after the image has larger ids than any visual row id shifted by four rows, so this maximum, and with
it the positions of the answer, is the same in both forms of the shift.

\begin{proposition}[Completeness of the three channels]
\label{prop:channels}
Under (A1) and (A2), for a fixed prompt the readout depends on the geometry of the image only through
(G)~the position differences $p_v - p_{v'}$ between visual tokens,
(O)~the position differences $p_v - p_n$ between visual tokens and tokens of $\mN$, and
(F)~the visual embeddings $e_v$.
\end{proposition}
\begin{proof}
The inputs are $(e_{\mV}, p_{\mV}, e_{\mN}, p_{\mN})$.
By (A2) $e_{\mN}$ carries nothing about the image, and by \cref{prop:shift} the ids enter through differences only, which
are either within $\mV$ or between $\mV$ and $\mN$ (differences within $\mN$ do not involve the image).
\end{proof}
\noindent
Two remarks follow.
First, the O channel contains more than the start of the image: under M-RoPE, the text after the image continues from
the largest of the image's row and column ids, so its positions also encode the size of the grid; the image-start
token has the id diagonally above-left of the top-left visual token.
Second, every vision encoder studied here can write position into its features (absolute position embeddings in
Qwen3-VL, GLM-4.6V and InternVL3.5; window partitions and the image border in Qwen2.5-VL and MiMo-VL). Whether F is
\emph{available} is therefore a property of the architecture, whereas whether it is \emph{used} is learned.

\begin{proposition}[Sum rule]
\label{prop:sum}
Let $\mV$ be partitioned into the target $\mT$ and groups $G_1, \dots, G_m$, and let $s_X = \partial y / \partial \delta_X$
be the slope of the readout when the row ids of the tokens $X$ are moved by $\delta_X$.
Under (A1) and (A3),
\begin{equation}
  s_{\mT} + \textstyle\sum_{k=1}^{m} s_{G_k} + s_{\mN} = 0 .
\end{equation}
\end{proposition}
\begin{proof}
By \cref{prop:shift}, $y(\delta, \dots, \delta) = y(0, \dots, 0)$ for every $\delta$; differentiate at $\delta = 0$.
\end{proof}
\noindent
With $a = s_{\mT}$, $w_k = -s_{G_k} / a$ and $w_{\mathrm{O}} = -s_{\mN} / a = s_{\mV} / a$ (\cref{cor:outside}), the rule
reads $\sum_k w_k + w_{\mathrm{O}} = 1$.
These weights are not a free choice: they are the only normalization under which the rule describes where the origin
of the id channels lies.
The rule holds to first order.
The probe uses finite shifts of four rows and a decoded box, and at this size the single-group slopes are not
additive; the residual $s_{\mT} + \sum_k s_{G_k} - s_{\mV}$ measures the departure (\cref{tab:closure}).
The rule does not constrain the F channel, because features cannot be translated like ids; we measure F with the
counterfactual feature shift.

\begin{corollary}[What compression can remove]
\label{cor:compress}
A compression method that deletes visual tokens and keeps the position ids of the others leaves $\mN$, the embeddings of
the kept tokens and their mutual position differences unchanged.
Through the id channels, it moves the origin by removing origin weight $w_k$ carried by deleted tokens of G.
\end{corollary}
\noindent
This motivates keeping the tokens that carry origin weight. Deletion also changes the context of the kept tokens,
so the box can move through features as well.
If the origin is read as a weighted average of its carriers, deleting a carrier renormalizes the weights on the
remaining ones and moves the origin towards them; the box then drifts by about $-a$ times this displacement.
This matches the drift observed on Qwen2.5-VL without row~0, where random context takes over the role of the origin
($s = -0.178$, \cref{tab:origin-matrix}).
Renumbering the kept tokens changes G and O at once, which is why it hurts every model that reads ids
(\cref{tab:design-alt,tab:newmodels-sets}).
With 1-D positions, as in InternVL3.5, \cref{prop:shift,prop:channels,prop:sum} hold with one axis; a row shift is a
shift by one row length.

\begin{table*}[t]
\caption{\textbf{Origin attribution matrix.} Slope of the predicted box centre (token rows per row of offset) when the
ids or the features of one token group are shifted. S: target plus random tokens; S+R: target plus row~0; full: the
uncompressed image. Positive: the box follows the shift.}
\label{tab:origin-matrix}
\SuppTabWide
\begin{tabular*}{\textwidth}{@{\extracolsep{\fill}}llcccc@{}}
\toprule
\textbf{Shifted group} & \textbf{Keep set} & \textbf{Qwen2.5-VL} & \textbf{Qwen3-VL} & \textbf{GLM-4.6V} & \textbf{MiMo-VL} \\
\SuppBand{6}{\textbf{Target}}
Target ids ($a$) & S & $+0.240$ & $+0.081$ & $+0.153$ & $+0.075$ \\
Target ids ($a$) & S+R & $+0.391$ & $+0.337$ & $+0.228$ & $+0.080$ \\
\SuppBand{6}{\textbf{G: in-grid ids}}
Row~0 & S+R & $-0.375$ & $-0.380$ & $-0.203$ & $-0.030$ \\
Row~0 & full & $-0.582$ & $-0.105$ & $-0.009$ & $-0.010$ \\
Last row & full & $+0.021$ & $-0.028$ & $-0.004$ & $+0.003$ \\
Random context & S & $-0.178$ & $-0.052$ & $-0.002$ & $-0.035$ \\
\SuppBand{6}{\textbf{O: out-of-grid ids}}
All visual ids & S & $+0.020$ & $+0.010$ & $+0.129$ & $+0.041$ \\
All visual ids & S+R & $+0.007$ & $+0.005$ & $+0.051$ & $+0.037$ \\
All visual ids & full & $-0.003$ & $-0.007$ & $-0.009$ & $+0.014$ \\
Image-start token & S & $-0.015$ & $-0.011$ & $-0.083$ & $-0.004$ \\
Image-start token & S+R & $-0.001$ & $+0.005$ & $-0.031$ & $+0.001$ \\
Image-start token & full & $-0.002$ & $+0.003$ & $-0.005$ & $+0.003$ \\
\SuppBand{6}{\textbf{F: features}}
Target features, top padding & S & $+0.157$ & $+0.098$ & $+0.098$ & $+0.382$ \\
Control, bottom padding & S & $-0.009$ & $-0.213$ & $-0.021$ & $-0.020$ \\
F (difference) & S & $+0.166$ & $+0.310$ & $+0.119$ & $+0.401$ \\
All kept features, top padding & S & $+0.293$ & $+0.159$ & $+0.168$ & $+0.723$ \\
\bottomrule
\end{tabular*}
\end{table*}

\subsection{Shift Protocol and Results}
\label{app:origin-results}
All cells use the 1{,}019 single-target samples of GRIP dev, kept position ids, and the same three keep sets for
every model: S, the target plus as many random tokens as row~0 would add ($r = 1/9$); S+R, the target plus row~0; and
the full image.
A cell moves the row ids of one group by $d = \pm 4$ rows ($|d| \le 8$ for the curves of Fig.~3 of the main paper) and
leaves all contents unchanged.
For samples where both runs return a box, we measure how far its centre moves from the unshifted prediction,
in token rows per row of offset. We fit the slope through the origin and estimate uncertainty by resampling
examples.
The groups are: the target tokens; the row-0 tokens outside the target; as many random context tokens; all visual
tokens; the image-start token alone (\texttt{<|vision\_start|>} on Qwen and MiMo-VL, \texttt{<|begin\_of\_image|>} on
GLM-4.6V); and, on the full image, each of eight horizontal bands by relative height (target tokens excluded; 300
samples).
The feature shift re-encodes the resized image with four blank rows (the processor's mean colour) added on top and
gives each target token the features of its own cell in that encoding, four rows lower, with its ids unchanged; the
control adds the rows at the bottom, so that the target keeps its distance from the top edge.
On Qwen3-VL the DeepStack features move with the embeddings.
Re-encoding with no added rows reproduces the original embeddings exactly on all four models.
In \cref{tab:origin-matrix}, a positive slope means that the box follows the shift, and the F row is the target
feature shift minus the bottom-padding control.

\Cref{tab:closure} tests the sum rule on 300 samples of the full image, paired over the samples that
answered every cell. In the table, $a = s_{\mT}$ is the target slope, $s_k$ the slope of the $k$-th of eight
horizontal bands from the top, and $s_{\mV}$ the slope when all visual ids move; at offsets of one and two rows,
the slopes are fitted through the origin over the offsets $\pm d$.
The residual stays close to zero for one- and two-row shifts but grows at four rows, consistent with a
first-order approximation. This check is most informative on the Qwen models, whose target slopes are larger.
We ran the small offsets and their zero-offset reference on a separate A100, so they are not paired with the
four-row runs.

\begin{table*}[t]
\caption{\textbf{Sum rule on the full image} (token rows per row of offset) at offsets of $d = 1$, $2$ and $4$ rows.
$a = s_{\mT}$: target slope; band slopes: $s_1$ for the top band and $\sum_{k \ge 2} s_k$ for the other seven
(at $d = 1$ and $2$ only their sum $\sum_k s_k$ was recorded, centred); Residual $= s_{\mT} + \sum_k s_k - s_{\mV}$;
CI: 95\% interval of the residual. The small offsets were run separately and are not paired with $d = 4$.}
\label{tab:closure}\label{tab:closure-small}
\SuppTabWide
\begin{tabular*}{\textwidth}{@{\extracolsep{\fill}}lcccccc@{}}
\toprule
& & \multicolumn{2}{c}{\textbf{Band slopes}} & & & \\
\cmidrule(lr){3-4}
\textbf{Model} & \boldmath$a = s_{\mT}$ & \boldmath$s_1$ & \boldmath$\sum_{k \ge 2} s_k$ & \boldmath$s_{\mV}$ &
  \textbf{Residual} & \textbf{95\% CI} \\
\SuppBand{7}{\textbf{Offset \boldmath$d = 1$ row}}
Qwen2.5-VL & $+0.431$ & \multicolumn{2}{c}{$-0.416$} & $-0.005$ & $+0.021$ & $[-0.084, +0.134]$ \\
Qwen3-VL & $+0.531$ & \multicolumn{2}{c}{$-0.550$} & $-0.015$ & $-0.004$ & $[-0.081, +0.072]$ \\
GLM-4.6V & $+0.009$ & \multicolumn{2}{c}{$-0.046$} & $-0.009$ & $-0.029$ & $[-0.077, +0.008]$ \\
MiMo-VL & $+0.054$ & \multicolumn{2}{c}{$-0.016$} & $-0.002$ & $+0.040$ & $[-0.010, +0.100]$ \\
\SuppBand{7}{\textbf{Offset \boldmath$d = 2$ rows}}
Qwen2.5-VL & $+0.355$ & \multicolumn{2}{c}{$-0.389$} & $-0.017$ & $-0.017$ & $[-0.085, +0.068]$ \\
Qwen3-VL & $+0.476$ & \multicolumn{2}{c}{$-0.504$} & $-0.015$ & $-0.012$ & $[-0.057, +0.032]$ \\
GLM-4.6V & $+0.042$ & \multicolumn{2}{c}{$-0.026$} & $+0.003$ & $+0.013$ & $[-0.002, +0.030]$ \\
MiMo-VL & $+0.047$ & \multicolumn{2}{c}{$-0.036$} & $+0.009$ & $+0.002$ & $[-0.029, +0.048]$ \\
\SuppBand{7}{\textbf{Offset \boldmath$d = 4$ rows}}
Qwen2.5-VL & $+0.298$ & $-0.673$ & $+0.139$ & $-0.005$ & $-0.230$ & $[-0.354, -0.099]$ \\
Qwen3-VL & $+0.275$ & $-0.195$ & $-0.333$ & $-0.009$ & $-0.244$ & $[-0.378, -0.121]$ \\
GLM-4.6V & $+0.048$ & $-0.021$ & $-0.132$ & $+0.003$ & $-0.108$ & $[-0.160, -0.051]$ \\
MiMo-VL & $+0.051$ & $-0.016$ & $-0.123$ & $+0.008$ & $-0.097$ & $[-0.162, -0.038]$ \\
\bottomrule
\end{tabular*}
\end{table*}

\begin{figure}[t]
  \centering
  \includegraphics[width=\linewidth]{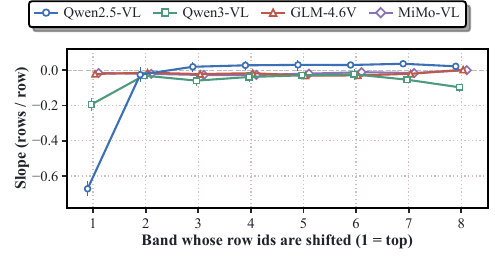}
  \caption{\textbf{Origin profile on the full image.} Slope of the predicted box centre when the row ids of one of
  eight horizontal bands are shifted by four rows (band~1: top), in token rows per row of offset. Bars: 95\% CIs.}
  \label{fig:profile}
\end{figure}

\Cref{fig:profile} compares the eight bands on the full image. The top band produces the largest response
on both Qwen models, though the lower bands together also contribute on Qwen3-VL. Shifting the bands moves the
box little on GLM-4.6V and MiMo-VL, consistent with the out-of-grid and feature responses in
\cref{tab:origin-matrix}.

\subsection{Reference Tokens at a Fixed Budget}
\label{sec:inv-ref}
\begin{figure*}[t]
  \centering
  \includegraphics[width=\textwidth]{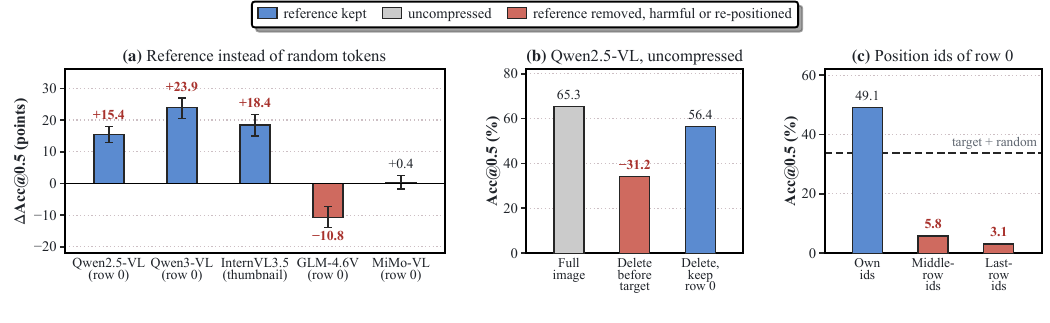}
  \caption{\textbf{Grounding needs a global reference.} Acc@0.5 on GRIP dev. (a)~Gain from keeping the reference
  tokens instead of as many random tokens at $1/9$; bars: 95\% CIs, bold: CI excludes 0. (b)~Deleting the tokens
  before the target, without compression. (c)~Row-0 tokens given the ids of another row; dashed: target plus random
  filler.}
  \label{fig:reference}
\end{figure*}

We compare two keep sets of the same size: the target with the reference tokens, and the target with an equal number
of random non-target tokens.
The reference is row~0 of the token grid on all models except InternVL3.5, where it is the whole-image thumbnail
(evaluated on the 957 dev samples with more than one tile).
\Cref{fig:reference}(a) shows the paired differences for the five models: row~0 helps both Qwen models and the
thumbnail helps InternVL3.5, whereas row~0 helps neither GLM-4.6V nor MiMo-VL, whose origin is not in the grid
(Sec.~3.2 of the main paper). Keeping the last row on Qwen2.5-VL, or the top row of the full image on InternVL3.5, does not
reproduce the gain, whereas token~0 alone adds 4.0 points on Qwen2.5-VL.

On the uncompressed Qwen2.5-VL, removing every visual token that precedes the target in raster order costs 31.2 points and shifts the
boxes upward; keeping row~0 recovers 71\% of this loss (\cref{fig:reference}(b)). Hiding row~0 from layer 16 onward
still removes 43\% of its gain, and blocking attention to row~0 from either visual or text tokens reduces the gain by
about half after placebo correction. Under the same budget, half of the target plus row~0 outperforms the whole target
on Qwen2.5-VL by 11.4 points.

Changing the ids of row~0 while keeping its content removes the benefit: row-0 tokens that take the ids of the middle
or last row do worse than random filler (\cref{fig:reference}(c)), so the reference is read through its position.
Conversely, replacing the content of row~0 with that of the middle or last row preserves 70\% or 54\% of the gain,
respectively. Renumbering the whole visual grid, without deleting any token, lowers Qwen2.5-VL from 67.6 to 30.1, and
on InternVL3.5 at $1/9$ renumbering lowers DivPrune from 32.6 to 9.5.

\subsection{Model-Specific Controls}
\textbf{InternVL3.5.}
We probe the 1-D position ids on 957 dev images with multiple tiles, using 16 ids per row of a view.
On the full image, shifting the thumbnail ids moves the box more than shifting the target tile, image-start
or random tile ids. When we keep only the target and thumbnail, shifting the thumbnail features produces a
larger response than shifting the ids of its target tokens. The thumbnail is the strongest carrier in these
tests, and the box responds to both its position and its content.

\textbf{GLM-4.6V and MiMo-VL.}
In \cref{tab:newmodels-sets}, replacing random context with row~0 lowers GLM-4.6V accuracy by 10.8 points
and shifts its boxes upward. The same replacement has little effect on MiMo-VL. Renumbering the retained
tokens also hurts GLM-4.6V much more than MiMo-VL, consistent with their different responses to position shifts.

\begin{table}[t]
\caption{\textbf{Controlled keep sets on GLM-4.6V and MiMo-VL} (dev, $1/9$, Acc@0.5 in \%). Differences are paired
against target plus random; re-idx.: kept tokens renumbered. With kept ids, the boxes of GLM-4.6V lie 2.6 rows above
the target on average with row~0 and 0.9 rows below it with random tokens.}
\label{tab:newmodels-sets}
\SuppTabCol
\begin{tabular*}{\linewidth}{@{\extracolsep{\fill}}lcccc@{}}
\toprule
& \multicolumn{2}{c}{\textbf{GLM-4.6V}} & \multicolumn{2}{c}{\textbf{MiMo-VL}} \\
\cmidrule(lr){2-3} \cmidrule(l){4-5}
\textbf{Target plus} & \textbf{Kept ids} & \textbf{Re-idx.} & \textbf{Kept ids} & \textbf{Re-idx.} \\
\midrule
as many random & 59.7 & 40.8 & 56.1 & 54.6 \\
row~0 & 48.9 & 41.9 & 56.5 & 54.1 \\
last row & 56.7 & 42.8 & 55.0 & 50.3 \\
\midrule
row~0 $-$ random & $-10.8$ & $+1.1$ & $+0.4$ & $-0.5$ \\
last row $-$ random & $-2.9$ & $+2.0$ & $-1.2$ & $-4.2$ \\
\bottomrule
\end{tabular*}
\end{table}

\subsection{Attention and Baseline Keep Sets}
\label{app:row0attn}
\begin{figure*}[t]
  \centering
  \includegraphics[width=\textwidth]{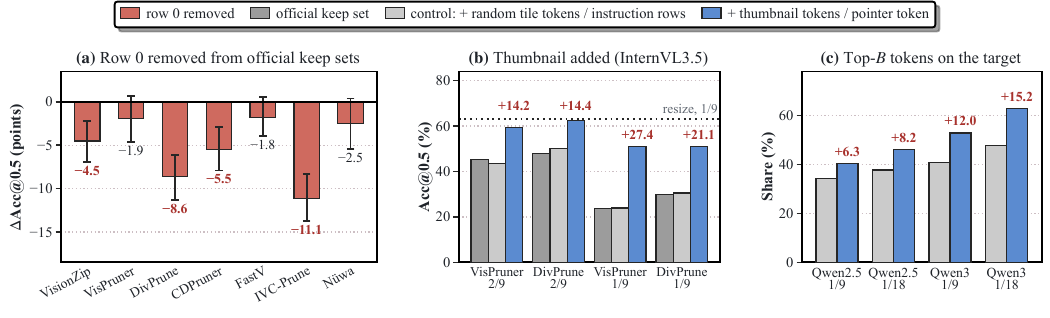}
  \caption{\textbf{Existing keep sets contain reference tokens that grounding relies on, and the pointer finds the
  target.} (a)~Removing
  row~0 from official keep sets (Qwen2.5-VL, $1/9$); bars: 95\% CIs, bold: CI below 0; for DivPrune, CDPruner and
  VisionZip the loss is 29--46\% of their accuracy. (b)~Adding thumbnail tokens to official keep sets (InternVL3.5);
  dotted: resize at $1/9$. (c)~Share of the top-$B$ tokens on the target. Numbers in (b, c): gain in points.}
  \label{fig:selection}
\end{figure*}

\Cref{fig:selection}(a) replaces row-0 tokens in the baseline keep sets with random tokens on Qwen2.5-VL
at $1/9$. We compare this intervention with replacing the same number of tokens in the last row.
For VisPruner, FastV and N\"uwa~\cite{huang2026nuwa}, the row-0 removal hurts more than random removal,
but the comparison with last-row removal is inconclusive. We edit N\"uwa's final keep set and leave its first
stage intact. IVC-Prune recovers more of the gain from row~0 when its coordinate tokens can fall on that row.

The pointer token, the last token of the answer prefix right before the first coordinate, selects more target
tokens than instruction attention alone when both score the tokens at layer $K-1$ on the tune split
(\cref{fig:selection}(c)), but on Qwen3-VL
the selected extent of the target still falls 1.73 tokens short of its right edge and 0.39 tokens short of its left
edge. On InternVL3.5, mid-layer scoring assigns 50--58\% of the retained budget to the thumbnail, compared with 16\%
under IVC-Prune; on the Qwen models, the corresponding share of row~0 is only 8--12\%.
\Cref{fig:selection}(b) swaps the thumbnail tokens that the official keep sets of InternVL3.5 miss into these keep
sets, against swapping in as many random tile tokens at the same budget; the dotted line marks the downscaled-image
baseline at $1/9$.

\begin{figure}[t]
  \centering
  \includegraphics[width=\linewidth]{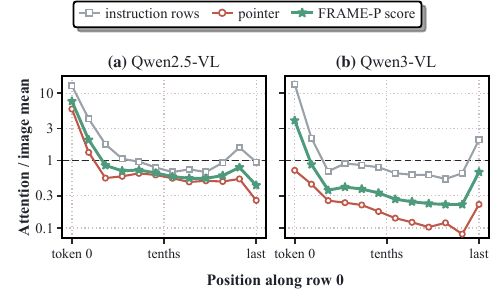}
  \caption{\textbf{Attention along row~0} at the scoring layer $K-1$, relative to the image mean (dashed; log scale).
  Inner points are the ten tenths of the row.}
  \label{fig:row0attn}
\end{figure}

At $1/9$, the FRAME-P score selects about three row-0 tokens on each Qwen model, two of which typically lie in the
first tenth of the row; the selected tokens span about 39\% and 52\% of the row on Qwen2.5-VL and Qwen3-VL,
respectively. \Cref{fig:row0attn} shows where this placement comes from (tune split; 443 and 440 single-target samples whose
target does not touch row~0). At the scoring layer, the instruction rows attend most to
the two ends of row~0 and little to its middle, whereas the pointer concentrates on the first tokens of the row; the
FRAME-P score, which weights the pointer by $\lambda = 0.75$, therefore peaks only at the left end. The explicit frame
complements the score: its carrier order starts at both endpoints of the row and then fills the remaining columns in
dyadic order (\cref{sec:m-infer}).

\subsection{Position Probe and Fine-Tuning Intervention}
\label{app:root}
\textbf{Position probe.}
For each model we take the visual embeddings that enter the language model, before any position id is applied, on the
$300$ single-box images of the fixed dev subset (about $48{,}000$ tokens per model).
A ridge regression predicts a token's distance from the top edge, in token rows, from its standardized embedding;
images are split $70/30$ into training and test images, and the regularization weight is chosen on held-out training
images.
On the test images $R^2$ is $0.84$ (MiMo-VL), $0.75$ (Qwen2.5-VL), $0.54$ (GLM-4.6V) and $0.48$ (Qwen3-VL); for the
relative row (row divided by grid height) it is $0.92$, $0.87$, $0.74$ and $0.57$.
When the features of each image are permuted among its tokens, which keeps the content statistics but destroys
position, $R^2$ lies between $0.06$ and $0.12$.
Position is therefore linearly decodable from the features of all four models, most strongly on MiMo-VL, the model
whose box follows the features most (\cref{tab:origin-matrix}).

\textbf{Fine-tuning test.}
We fine-tune the language model of Qwen2.5-VL-7B with LoRA (rank $16$ on the query and value projections of every
decoder layer, learning rate $10^{-4}$, one pass over $3{,}000$ single-target samples, cross-entropy on the official
answer string).
The samples and their images are disjoint from the tune, dev and held-out splits of GRIP and from the RefCOCO-family
test splits.
The two runs use the same samples, steps and seed and differ only in which visual tokens receive a random row offset
of up to six rows: the tokens of row~0 (\emph{jitter}) or as many random other visual tokens (\emph{control}).
If the model reads its origin from row~0, jitter should reduce the row-0 slope and the gain from keeping row~0 and
shift the response to another channel, whereas the control should change neither.
After merging the adapters, we run the origin attribution probe on both fine-tuned models, on the same $300$ samples at
$1/9$ with original position ids (\cref{tab:root-lora}). The base-model cells of this table are computed on these
$300$ samples and therefore differ slightly from \cref{tab:origin-matrix}, which uses $1{,}019$ samples.

\begin{table*}[t]
\caption{\textbf{Origin attribution probe before and after two LoRA fine-tunes} (Qwen2.5-VL-7B, $1/9$). Last column:
paired difference between jitter and the base model.}
\label{tab:root-lora}
\SuppTabWide
\begin{tabular*}{\textwidth}{@{\extracolsep{\fill}}llcccc@{}}
\toprule
& & & \multicolumn{2}{c}{\textbf{LoRA fine-tune}} & \\
\cmidrule(lr){4-5}
\textbf{Probe cell} & \textbf{Keep set} & \textbf{Base model} & \textbf{Control} & \textbf{Jitter} &
  \textbf{Jitter $-$ base} \\
\SuppBand{6}{\textbf{Slope of the box centre} (token rows per row of offset)}
Row-0 ids & S+R & $-0.392$ & $-0.395$ & $-0.093$ & $+0.299$ \\
Target ids & S+R & $+0.389$ & $+0.389$ & $+0.132$ & $-0.257$ \\
Target ids & S & $+0.233$ & $+0.227$ & $+0.118$ & $-0.115$ \\
Random context ids & S & $-0.262$ & $-0.230$ & $-0.116$ & $+0.146$ \\
All visual ids & S & $+0.009$ & $+0.010$ & $+0.013$ & $+0.003$ \\
All visual ids & S+R & $+0.009$ & $+0.001$ & $+0.017$ & $+0.009$ \\
Target features (F) & S & $+0.158$ & $+0.156$ & $+0.208$ & $+0.050$ \\
\SuppBand{6}{\textbf{Compressed diagnostic accuracy} (Acc@0.5 in \%)}
Target + random & S & $35.3$ & $30.7$ & $26.0$ & $-9.3$ \\
Target + row~0 & S+R & $50.7$ & $50.3$ & $36.0$ & $-14.7$ \\
Gain of row~0 & & $+15.3$ & $+19.7$ & $+10.0$ & $-5.3$ \\
\bottomrule
\end{tabular*}
\end{table*}

Consistent with this hypothesis, the row-0 offsets reduce the response to ids and increase the response to features, whereas the control
leaves the row-0 and feature slopes within $0.003$ of the base model. Accuracy on the compressed diagnostic sets falls by
9--15 points relative to the base model, but uncompressed accuracy does not: on all 1,198 dev expressions with a
target, it is 67.6 for the base model, 68.0 for the control and 68.7 after the row-0 offsets. The intervention covers
one model and one seed.

\section{FRAME-P Implementation and Ablations}
\label{app:more-method}

\subsection{Selection and Inference}
\label{sec:m-infer}
\Cref{alg:framep} gives the selection procedure. From layer $K$ on, the hidden states and the KV caches of earlier
layers keep the same retained visual tokens with their original position IDs; both drop the probe and keep the prompt
text. Selection needs only the query rows of the attention at layer $K-1$, which can be computed from that layer's
queries and keys, so all other layers can keep fused attention kernels. Multi-image inputs use a separate budget for
each image.

\begin{algorithm}[t]
  \caption{\textbf{FRAME-P token selection at layer $K$} (one image)}
  \label{alg:framep}
  \small
  \algrenewcommand\algorithmicrequire{\textbf{Input:}}
  \algrenewcommand\algorithmicensure{\textbf{Output:}}
  \algrenewcommand{\algorithmiccomment}[1]{\hfill{\color{gray}$\triangleright$~#1}}
  \begin{algorithmic}[1]
    \Require head-averaged attention $\bar{A}$ of layer $K{-}1$; pointer row $q_{\text{ptr}}$;
    \Statex \hspace{\algorithmicindent}instruction rows $\mQ_{\text{ins}}$; visual tokens $\mV$, $|\mV| = N$;
    \Statex \hspace{\algorithmicindent}ratio $r$; share $\rho$; carrier order $C$; cap $c w$; mix $\lambda$
    \Ensure keep set $\mS \subseteq \mV$ with $|\mS| = B$
    \State $B \gets \lceil r N \rceil$ \Comment{token budget}
    \State $a_{\text{ptr}} \gets \operatorname{normalize}_{\mV}\big(\bar{A}[q_{\text{ptr}}, \mV]\big)$ \Comment{pointer}
    \State $a_{\text{ins}} \gets \operatorname{normalize}_{\mV}\big(\textstyle\sum_{q \in \mQ_{\text{ins}}} \bar{A}[q, \mV]\big)$
      \Comment{instruction}
    \State $s \gets \lambda\, a_{\text{ptr}} + (1 - \lambda)\, a_{\text{ins}}$ \Comment{evidence score}
    \State $n_F \gets \min\big(\operatorname{round}(\rho B),\, \lceil c w \rceil,\, B - 1\big)$ \Comment{frame size}
    \State $\mF \gets C[1{:}n_F]$ \Comment{reference frame}
    \State $\mE \gets$ the $B - n_F$ tokens of $\mV \setminus \mF$ with the highest $s$
    \State \Return $\mS = \mF \cup \mE$
  \end{algorithmic}
  \vspace{2pt}
  {\footnotesize\itshape $\mS$ keeps its original position ids; the probe and $\mV \setminus \mS$ are dropped from layer
  $K$ on and from the KV cache of layers $< K$.\par}
\end{algorithm}

On Qwen, the 12-token probe ends at the opening bracket of the first \verb|bbox_2d| array; on InternVL, the probe
includes the expression in \verb|<ref>| and ends at \verb|</ref><box>[[|. Both therefore stop before the first
coordinate. For the row-0 frame on Qwen, the carrier order starts at the two endpoints of the row and then visits the
remaining columns in dyadic order; the thumbnail variants use the analogous coarse-to-fine lattice.

\subsection{Calibration and Sensitivity}
\label{sec:exp-robust}
Both hyperparameters are chosen on the 600 tune samples with a target (\cref{tab:grids}).
The frame share $\rho$ is selected from $\{0, 0.20, 0.25, 0.30\}$ by the mean tune accuracy at $1/9$ and $1/18$;
the table also lists $0.10$ and $0.15$ for all three models.
The shared pointer weight $\lambda = 0.75$ is selected from $\{0, 0.5, 0.75, 1\}$ with the forced-prefix variant of the
probe, at $\rho = 0$ on Qwen2.5-VL and InternVL3.5 and $\rho = 0.25$ on Qwen3-VL; the table also reports the deployed
variant, which drops the probe before generation. For GLM-4.6V and MiMo-VL, we set $\rho=0$ from
the origin probe, and no share $\rho>0$ gives a consistent gain on either model (\cref{tab:grids}(c)). Using $\rho=0.30$ for all three main models changes any cell by at most 0.7 points, and at
larger budgets the half-row cap limits the sensitivity to $\rho$.

\begin{table*}[tb]
\caption{\textbf{Tune-split grids} (Acc@0.5 in \%). (a, b)~Three main models, $1/9$\,/\,$1/18$; \textbf{bold}: highest
mean over the two budgets. (c)~GLM-4.6V and MiMo-VL, mean of $1/9$ and $1/18$, with the paired difference to
$\rho = 0$ in parentheses.}
\label{tab:grids}\label{tab:newmodels-rho}
\SuppTabWide
\newcommand{\gp}[2]{#1\,/\,#2}
\begin{tabular*}{\textwidth}{@{\extracolsep{\fill}}l*{6}{c}@{}}
\toprule
\SuppPanel{7}{\textbf{(a) Frame share \boldmath$\rho$} (final configuration)}
\textbf{Model} & \textbf{0} & \textbf{0.10} & \textbf{0.15} & \textbf{0.20} & \textbf{0.25} & \textbf{0.30} \\
\midrule
Qwen2.5-VL & \gp{64.3}{58.2} & \gp{64.7}{59.8} & \gp{65.5}{60.7} & \gp{64.7}{61.7} & \gp{65.3}{61.2} & \textbf{\gp{66.2}{62.2}} \\
Qwen3-VL & \gp{65.3}{62.0} & \gp{66.5}{59.8} & \gp{67.7}{61.0} & \gp{67.2}{61.7} & \gp{67.5}{61.3} & \textbf{\gp{67.8}{61.7}} \\
InternVL3.5 & \textbf{\gp{68.0}{66.0}} & \gp{68.0}{65.0} & \gp{68.2}{63.8} & \gp{68.3}{63.8} & \gp{68.8}{63.5} & \gp{67.7}{64.3} \\
\midrule
\SuppPanel{7}{\textbf{(b) Pointer weight \boldmath$\lambda$} (forced-prefix probe)}
\textbf{Model} & \textbf{0} & \textbf{0.5} & \textbf{0.75} & \textbf{1} & \multicolumn{2}{c}{\textbf{Final form ($\lambda = 0.75$)}} \\
\midrule
Qwen2.5-VL & \gp{60.8}{50.7} & \gp{63.8}{58.3} & \textbf{\gp{64.7}{58.0}} & \gp{64.2}{56.2} & \multicolumn{2}{c}{\gp{64.3}{58.2}} \\
Qwen3-VL & \gp{65.0}{60.3} & \gp{68.3}{60.7} & \textbf{\gp{68.2}{61.7}} & \gp{67.7}{61.8} & \multicolumn{2}{c}{\gp{67.5}{61.3}} \\
InternVL3.5 & \gp{67.8}{63.5} & \gp{68.5}{63.8} & \textbf{\gp{68.2}{66.0}} & \gp{67.8}{64.0} & \multicolumn{2}{c}{\gp{68.0}{66.0}} \\
\midrule
\SuppPanel{7}{\textbf{(c) Frame share \boldmath$\rho$ on GLM-4.6V and MiMo-VL} (deployed: $\rho = 0$)}
\textbf{Model} & \textbf{0} & \textbf{0.10} & \textbf{0.15} & \textbf{0.20} & \textbf{0.25} & \textbf{0.30} \\
\midrule
GLM-4.6V & \textbf{75.42} & 75.17 ($-$0.25) & 75.17 ($-$0.25) & 74.83 ($-$0.58) & 75.25 ($-$0.17) & 75.08 ($-$0.33) \\
MiMo-VL & 46.33 & \textbf{47.83} (+1.50) & 46.08 ($-$0.25) & 45.92 ($-$0.42) & 45.50 ($-$0.83) & 45.00 ($-$1.33) \\
\bottomrule
\end{tabular*}
\end{table*}

\subsection{Layer and Component Ablations}
\label{app:layer}
\label{sec:exp-ablation}
The three main models prune at the same layers as IVC-Prune, and the layer sweep in \cref{tab:layer} varies only $K$.
Pruning earlier sharply reduces accuracy, whereas pruning later brings little or no gain at a higher cost.
\Cref{tab:ablation} starts from FRAME-base, which prunes at layer $K$ using instruction attention alone.
The pointer gives the larger gain on Qwen2.5-VL, while the frame contributes more on Qwen3-VL at $1/9$.
The probe is first tested as a forced answer prefix, then removed before decoding so the model can generate
its own answer.

\begin{table*}[tb]
\caption{\textbf{Pruning layer $K$} (dev, $1/9$, Acc@0.5 in \%). Shaded: layer used in the paper; --: Qwen2.5-VL has only 28 layers.}
\label{tab:layer}
\SuppTabWide
\begin{tabular*}{\textwidth}{@{\extracolsep{\fill}}l*{9}{c}@{}}
\toprule
\textbf{Layer \boldmath$K$} & \textbf{4} & \textbf{8} & \textbf{12} & \textbf{14} & \textbf{16} & \textbf{20} & \textbf{22} & \textbf{24} & \textbf{28} \\
\midrule
Qwen2.5-VL & 11.9 & 19.2 & 44.5 & 44.3 & \cellcolor{oursrow}\underline{65.6} & 64.9 & 60.9 & 55.8 & -- \\
Qwen3-VL & 24.5 & 32.7 & 39.8 & 50.8 & 64.2 & 67.5 & \cellcolor{oursrow}\underline{68.9} & 67.6 & 60.1 \\
\bottomrule
\end{tabular*}
\end{table*}

\begin{table*}[tb]
\caption{\textbf{Component ladder on dev} (Acc@0.5 in \%). Small grey numbers: change from the step above. Grey text:
best official method; cream rows: final FRAME-P. Intermediate steps keep the probe as a forced answer prefix (and use a
25\% frame on Qwen3-VL), so they differ slightly from the single-component rows of Tab.~6 of the main paper; the first
and final rows coincide with it.}
\label{tab:ablation}
\SuppTabWide
\newcommand{\dd}[1]{\,{\scriptsize\textcolor{GBMuted}{$#1$}}}
\begin{tabularx}{\textwidth}{@{}lYYYY@{}}
\toprule
\textbf{Step} & \boldmath$r = 1/3$ & \boldmath$r = 2/9$ & \boldmath$r = 1/9$ & \boldmath$r = 1/18$ \\
\SuppBand{5}{\textbf{Qwen2.5-VL-7B} (uncompressed 67.6)}
\refrow{Best official method} & \refrow{65.6} & \refrow{63.6} & \refrow{57.6} & \refrow{47.6} \\
FRAME-base & 66.5 & 65.8 & 59.6 & 50.0 \\
+ pointer & 67.3\dd{+0.8} & 66.7\dd{+0.9} & 63.4\dd{+3.8} & 57.8\dd{+7.8} \\
\PaperTableOurs
\textbf{+ frame 30\%, drop probe} & 67.4\dd{+0.2} & 67.2\dd{+0.5} & 65.6\dd{+2.2} & 59.3\dd{+1.5} \\
\quad\textit{vs.}\ FastV's query row (last token) & 56.7 & 47.6 & 29.7 & 19.0 \\
\quad\textit{vs.}\ pruning at layer 8 & 50.4 & 38.7 & 19.2 & 8.7 \\
\SuppBand{5}{\textbf{Qwen3-VL-8B} (uncompressed 73.5)}
\refrow{Best official method} & \refrow{70.9} & \refrow{67.7} & \refrow{59.6} & \refrow{51.1} \\
FRAME-base & 71.8 & 68.4 & 60.9 & 57.5 \\
+ frame 25\% & 72.7\dd{+0.9} & 70.5\dd{+2.0} & 66.6\dd{+5.7} & 60.3\dd{+2.8} \\
+ pointer & 73.2\dd{+0.5} & 73.1\dd{+2.7} & 69.5\dd{+2.9} & 62.4\dd{+2.1} \\
dropped probe & 73.5\dd{+0.3} & 72.6\dd{-0.5} & 68.7\dd{-0.8} & 62.3\dd{-0.1} \\
\PaperTableOurs
\textbf{frame 30\%} & 73.5\dd{+0.0} & 72.6\dd{+0.0} & 68.9\dd{+0.3} & 62.0\dd{-0.3} \\
\SuppBand{5}{\textbf{InternVL3.5-8B} (uncompressed 69.1)}
\refrow{Best official method} & \refrow{65.7} & \refrow{64.5} & \refrow{64.5} & \refrow{37.4} \\
FRAME-base & 68.4 & 69.1 & 65.9 & 61.6 \\
+ pointer & 68.9\dd{+0.5} & 68.3\dd{-0.8} & 67.2\dd{+1.3} & 63.2\dd{+1.6} \\
\PaperTableOurs
\textbf{drop probe} & 68.8\dd{-0.2} & 68.4\dd{+0.2} & 67.4\dd{+0.2} & 63.8\dd{+0.6} \\
\quad\textit{with} a 30\% thumbnail frame & 69.4 & 68.3 & 66.7 & 64.3 \\
\bottomrule
\end{tabularx}
\end{table*}

\subsection{Frame Variants and Box Offsets}
\label{app:frame-bias}
\Cref{tab:design-alt} replaces one design choice of FRAME-P at a time on the 1,198 dev samples with a target.
FRAME-P uses row~0, a spread order, a half-row cap and kept position ids; every frame variant keeps its frame size
$|\mF|$. Its columns $k_0$, $\Delta x$ and $\Delta y$ report where the
predicted box moves under each replacement, on the samples with one target box (1,013 on Qwen2.5-VL and 1,008 on Qwen3-VL); negative
$\Delta x$ and $\Delta y$ mean shifts to the left and upwards.
Restricting the frame to the left end of row~0 shifts Qwen3-VL's boxes left by 0.49 columns at $1/9$ and costs it
6.7 points; on Qwen2.5-VL, whose boxes do not move horizontally, the same frame changes accuracy by less than one
point. Targets on the right lose more accuracy than those near the frame. A random order performs similarly to the
dyadic order, which is consistent with broad coverage mattering more than the exact ordering. Removing the half-row cap
keeps more frame tokens but improves neither Qwen model; at $1/18$ the cap rarely binds.
Moving the frame off row~0 is costly: a frame of the same size on the last row, on column~0 or on IVC-Prune's coordinate tokens (IVC coords.) moves the boxes downwards on both models (up to $+0.41$ rows) and, on Qwen3-VL, also to the left,
and it lowers accuracy by up to 6.5 points. This matches the readout of Sec.~3.2 of the main paper, in which the box is placed
relative to a reference at the top of the grid. Renumbering the kept tokens costs the most: 8.8 points on Qwen2.5-VL
and more than 25 points on Qwen3-VL.

\begin{table*}[tb]
\caption{\textbf{Design alternatives and where the box moves} (dev). First row: Acc@0.5 of FRAME-P in \%. Other rows:
paired change in points when one component is replaced ($1/9$, $1/18$), row-0 tokens kept ($k_0$) and change of the
predicted box centre against FRAME-P in token columns ($\Delta x$) and rows ($\Delta y$), measured at $1/9$ on the
samples with one target box.}
\label{tab:design-alt}\label{tab:frame-bias}
\SuppTabWide
\begin{tabularx}{\textwidth}{@{}l*{10}{Y}@{}}
\toprule
& \multicolumn{5}{c}{\textbf{Qwen2.5-VL}} & \multicolumn{5}{c}{\textbf{Qwen3-VL}} \\
\cmidrule(lr){2-6}\cmidrule(l){7-11}
& \multicolumn{2}{c}{\textbf{Accuracy}} & \multicolumn{3}{c}{\textbf{Box at \boldmath$1/9$}} &
  \multicolumn{2}{c}{\textbf{Accuracy}} & \multicolumn{3}{c}{\textbf{Box at \boldmath$1/9$}} \\
\cmidrule(lr){2-3}\cmidrule(lr){4-6}\cmidrule(lr){7-8}\cmidrule(l){9-11}
\textbf{Variant} & \boldmath$1/9$ & \boldmath$1/18$ & \boldmath$k_0$ & \boldmath$\Delta x$ & \boldmath$\Delta y$ &
  \boldmath$1/9$ & \boldmath$1/18$ & \boldmath$k_0$ & \boldmath$\Delta x$ & \boldmath$\Delta y$ \\
\midrule
\PaperTableOurs
\textbf{FRAME-P (ours)} & 65.6 & 59.3 & 14.1 & 0.00 & 0.00 & 68.9 & 62.0 & 12.1 & 0.00 & 0.00 \\
\SuppBand{11}{\textbf{Order of row~0}}
left to right & $-$0.7 & +0.7 & 13.5 & $-$0.03 & $-$0.01 & $-$6.7 & $-$8.8 & 11.8 & $-$0.49 & +0.09 \\
centre out & $-$0.1 & $-$1.3 & 15.1 & $-$0.05 & +0.05 & $-$1.4 & +0.6 & 13.2 & $-$0.25 & +0.06 \\
ends inward & $-$0.8 & +0.8 & 13.5 & $-$0.01 & +0.02 & $-$0.8 & $-$2.4 & 11.7 & $-$0.04 & $-$0.02 \\
random & $-$0.3 & $-$0.2 & 14.3 & 0.00 & $-$0.02 & +0.5 & +0.3 & 12.6 & $-$0.04 & +0.03 \\
\SuppBand{11}{\textbf{Frame carrier (same size)}}
last row & $-$3.9 & $-$6.5 & 2.6 & $-$0.08 & +0.41 & $-$5.6 & $-$2.3 & 2.2 & $-$0.37 & +0.31 \\
column~0 & $-$0.3 & $-$1.1 & 2.7 & $-$0.16 & +0.19 & $-$6.4 & $-$2.6 & 2.4 & $-$0.37 & +0.25 \\
IVC-Prune's coordinate tokens & $-$1.3 & $-$1.3 & 5.2 & $-$0.02 & +0.11 & $-$5.7 & $-$3.8 & 2.5 & $-$0.36 & +0.26 \\
uniform grid & +0.1 & $-$2.0 & 8.1 & $-$0.09 & +0.15 & +0.1 & +1.0 & 7.0 & $-$0.07 & +0.13 \\
\SuppBand{11}{\textbf{Frame size}}
whole row (no cap) & +0.0 & $-$0.1 & 18.8 & $-$0.01 & $-$0.03 & $-$0.5 & $-$0.1 & 15.4 & $-$0.03 & $-$0.03 \\
\SuppBand{11}{\textbf{Position ids}}
reindexed & $-$8.8 & $-$8.8 & 14.1 & 0.00 & +0.61 & $-$25.5 & $-$26.3 & 12.1 & $-$0.46 & +0.25 \\
\bottomrule
\end{tabularx}
\end{table*}

\section{Additional Benchmark Results}
\label{app:results}

\subsection{Held-Out Results and Significance}
\label{app:stats}
\Cref{tab:main-heldout} compares FRAME-P with the strongest dev baselines on the three main models at the
two lowest retention ratios, using 2,199 held-out expressions with a target. All 18 GRIP comparisons remain significant
after Holm correction (\cref{tab:stats18}). The advantage also holds under Acc@0.75 and mIoU when we choose
the reference separately for each metric (\cref{tab:metrics}). We count a missing or invalid box as zero IoU.

\begin{table}[t]
\caption{\textbf{Held-out results on the five VLMs} (Acc@0.5 in \%; 2,199 expressions with a target). Marks as in
Tab.~2 of the main paper, ranked within each model; FRAME-base is not ranked; $^\dagger$: over budget, not ranked.
GLM-4.6V and MiMo-VL are compared with the two strongest dev baselines.}
\label{tab:main-heldout}\label{tab:extra-heldout}
\SuppTabCol
\begin{tabularx}{\linewidth}{@{}lYY@{}}
\toprule
\textbf{Method} & \boldmath$r = 1/9$ & \boldmath$r = 1/18$ \\
\SuppBand{3}{\textbf{Qwen2.5-VL-7B} (uncompressed 67.8)}
IVC-Prune~\cite{sun2026ivcprune}\venue{ICLR'26} & \tsecond{57.7} & \tsecond{47.7} \\
N\"{u}wa~\cite{huang2026nuwa}\venue{ICLR'26} & \tthird{49.2} & \tthird{36.8} \\
FRAME-base & 60.4 & 50.6 \\
\PaperTableOurs
\textbf{FRAME-P (ours)} & \tbest{64.7} & \tbest{58.9} \\
\SuppBand{3}{\textbf{Qwen3-VL-8B} (uncompressed 73.3)}
IVC-Prune~\cite{sun2026ivcprune}\venue{ICLR'26} & \tsecond{59.3} & \tsecond{50.8} \\
Resize & \tthird{57.1} & \tthird{40.2} \\
FastV~\cite{chen2024image}\venue{ECCV'24} & 29.5 & 11.3 \\
FRAME-base & 61.3 & 56.0 \\
\PaperTableOurs
\textbf{FRAME-P (ours)} & \tbest{68.5} & \tbest{61.8} \\
\SuppBand{3}{\textbf{InternVL3.5-8B} (uncompressed 68.0)}
Resize & 63.3$^\dagger$ & 63.3$^\dagger$ \\
FastV~\cite{chen2024image}\venue{ECCV'24} & \tsecond{53.3} & \tsecond{38.8} \\
IVC-Prune~\cite{sun2026ivcprune}\venue{ICLR'26} & \tthird{51.3} & \tthird{35.8} \\
FRAME-base & 64.8 & 61.2 \\
\PaperTableOurs
\textbf{FRAME-P (ours)} & \tbest{66.3} & \tbest{63.5} \\
\SuppBand{3}{\textbf{GLM-4.6V}}
PyramidDrop~\cite{xing2025pyramiddrop}\venue{CVPR'25} & 64.1 & \tsecond{58.5} \\
IVC-Prune~\cite{sun2026ivcprune}\venue{ICLR'26} & \tsecond{65.1} & 56.5 \\
\PaperTableOurs
\textbf{FRAME-P (ours)} & \tbest{71.6} & \tbest{71.4} \\
\SuppBand{3}{\textbf{MiMo-VL}}
PyramidDrop~\cite{xing2025pyramiddrop}\venue{CVPR'25} & 44.6 & 32.5 \\
IVC-Prune~\cite{sun2026ivcprune}\venue{ICLR'26} & \tsecond{48.7} & \tsecond{34.1} \\
\PaperTableOurs
\textbf{FRAME-P (ours)} & \tbest{51.6} & \tbest{42.8} \\
\bottomrule
\end{tabularx}
\end{table}

\begin{table*}[tb]
\caption{\textbf{The 18 main comparisons in full.} Ref.: strongest in-budget official method; $\Delta$: paired
difference in points; fixed\,/\,broken: samples that only FRAME-P\,/\,only Ref.\ answers correctly; $p$: exact McNemar
test; $p_{\text{Holm}}$: Holm-corrected within the 12 dev and the six held-out comparisons.}
\label{tab:stats18}
\SuppTabWide
\begin{tabular*}{\textwidth}{@{\extracolsep{\fill}}lllcccc@{}}
\toprule
\textbf{Model} & \boldmath$r$ & \textbf{Ref.} & \boldmath$\Delta$ & \textbf{Fixed\,/\,broken} & \boldmath$p$ & \boldmath$p_{\text{Holm}}$ \\
\SuppBand{7}{\textbf{Dev} ($n = 1{,}198$)}
Qwen2.5-VL & $1/3$ & IVC-Prune & $+1.8$ & 55\,/\,33 & $2.5{\cdot}10^{-2}$ & $2.5{\cdot}10^{-2}$ \\
 & $2/9$ & IVC-Prune & $+3.6$ & 92\,/\,49 & $3.7{\cdot}10^{-4}$ & $1.8{\cdot}10^{-3}$ \\
 & $1/9$ & IVC-Prune & $+8.0$ & 167\,/\,71 & $4.3{\cdot}10^{-10}$ & $3.4{\cdot}10^{-9}$ \\
 & $1/18$ & IVC-Prune & $+11.7$ & 246\,/\,106 & $6.0{\cdot}10^{-14}$ & $6.6{\cdot}10^{-13}$ \\
\addlinespace[2pt]
Qwen3-VL & $1/3$ & IVC-Prune & $+2.7$ & 61\,/\,29 & $9.7{\cdot}10^{-4}$ & $3.6{\cdot}10^{-3}$ \\
 & $2/9$ & IVC-Prune & $+4.9$ & 98\,/\,39 & $4.9{\cdot}10^{-7}$ & $3.4{\cdot}10^{-6}$ \\
 & $1/9$ & IVC-Prune & $+9.3$ & 172\,/\,60 & $1.0{\cdot}10^{-13}$ & $1.0{\cdot}10^{-12}$ \\
 & $1/18$ & IVC-Prune & $+10.9$ & 228\,/\,97 & $2.6{\cdot}10^{-13}$ & $2.4{\cdot}10^{-12}$ \\
\addlinespace[2pt]
InternVL3.5 & $1/3$ & FastV & $+3.1$ & 78\,/\,41 & $8.9{\cdot}10^{-4}$ & $3.6{\cdot}10^{-3}$ \\
 & $2/9$ & Resize & $+3.9$ & 101\,/\,54 & $2.0{\cdot}10^{-4}$ & $1.2{\cdot}10^{-3}$ \\
 & $1/9$ & Resize & $+2.8$ & 102\,/\,68 & $1.1{\cdot}10^{-2}$ & $2.2{\cdot}10^{-2}$ \\
 & $1/18$ & FastV & $+26.4$ & 364\,/\,48 & $3.3{\cdot}10^{-61}$ & $5.6{\cdot}10^{-60}$ \\
\SuppBand{7}{\textbf{Held-out} ($n = 2{,}199$)}
Qwen2.5-VL & $1/9$ & IVC-Prune & $+7.0$ & 278\,/\,125 & $1.8{\cdot}10^{-14}$ & $2.2{\cdot}10^{-13}$ \\
 & $1/18$ & IVC-Prune & $+11.2$ & 418\,/\,171 & $7.6{\cdot}10^{-25}$ & $1.1{\cdot}10^{-23}$ \\
\addlinespace[2pt]
Qwen3-VL & $1/9$ & IVC-Prune & $+9.2$ & 313\,/\,111 & $2.3{\cdot}10^{-23}$ & $3.2{\cdot}10^{-22}$ \\
 & $1/18$ & IVC-Prune & $+11.1$ & 427\,/\,184 & $3.3{\cdot}10^{-23}$ & $4.2{\cdot}10^{-22}$ \\
\addlinespace[2pt]
InternVL3.5 & $1/9$ & FastV & $+13.0$ & 377\,/\,92 & $5.4{\cdot}10^{-42}$ & $8.7{\cdot}10^{-41}$ \\
 & $1/18$ & FastV & $+24.7$ & 640\,/\,96 & $1.7{\cdot}10^{-99}$ & $3.0{\cdot}10^{-98}$ \\
\bottomrule
\end{tabular*}
\end{table*}

\begin{table*}[tb]
\caption{\textbf{Other box metrics} (in \%). FRAME-P against the best in-budget official method of each metric
(superscript R = resize, F = FastV when it differs from the Acc@0.5 choice); $\Delta$: difference in points.}
\label{tab:metrics}
\SuppTabWide
\setlength{\tabcolsep}{3pt}
\begin{tabular*}{\textwidth}{@{\extracolsep{\fill}}lll*{9}{c}@{}}
\toprule
& & & \multicolumn{3}{c}{\textbf{Acc@0.5}} & \multicolumn{3}{c}{\textbf{Acc@0.75}} & \multicolumn{3}{c}{\textbf{mIoU}} \\
\cmidrule(lr){4-6} \cmidrule(lr){7-9} \cmidrule(l){10-12}
\textbf{Model} & \boldmath$r$ & \textbf{Ref.} & \textbf{Ours} & \textbf{Ref.} & \boldmath$\Delta$ & \textbf{Ours} & \textbf{Ref.} & \boldmath$\Delta$ & \textbf{Ours} & \textbf{Ref.} & \boldmath$\Delta$ \\
\SuppBand{12}{\textbf{Dev}}
Qwen2.5-VL-7B & $1/3$ & IVC-Prune & 67.4 & 65.6 & +1.8 & 53.5 & 48.2 & +5.3 & 62.6 & 60.3 & +2.3 \\
 & $2/9$ & IVC-Prune & 67.2 & 63.6 & +3.6 & 52.1 & 42.6 & +9.5 & 61.9 & 57.2 & +4.7 \\
 & $1/9$ & IVC-Prune & 65.6 & 57.6 & +8.0 & 43.0 & 28.6 & +14.4 & 58.2 & 51.3 & +6.9 \\
 & $1/18$ & IVC-Prune & 59.3 & 47.6 & +11.7 & 31.1 & 18.4 & +12.8 & 52.4 & 43.8 & +8.6 \\
\addlinespace[2pt]
Qwen3-VL-8B & $1/3$ & IVC-Prune & 73.5 & 70.9 & +2.7 & 59.6 & 53.5$^{\text{R}}$ & +6.1 & 66.7 & 62.9$^{\text{R}}$ & +3.8 \\
 & $2/9$ & IVC-Prune & 72.6 & 67.7 & +4.9 & 57.5 & 47.4$^{\text{R}}$ & +10.1 & 65.1 & 59.0 & +6.0 \\
 & $1/9$ & IVC-Prune & 68.9 & 59.6 & +9.3 & 46.5 & 29.9$^{\text{R}}$ & +16.6 & 60.4 & 51.7 & +8.7 \\
 & $1/18$ & IVC-Prune & 62.0 & 51.1 & +10.9 & 31.2 & 19.0 & +12.2 & 54.0 & 46.6 & +7.4 \\
\addlinespace[2pt]
InternVL3.5-8B & $1/3$ & FastV & 68.8 & 65.7 & +3.1 & 54.9 & 50.2 & +4.8 & 63.8 & 60.6 & +3.2 \\
 & $2/9$ & Resize & 68.4 & 64.5 & +3.9 & 54.5 & 46.3$^{\text{F}}$ & +8.2 & 63.4 & 58.8 & +4.6 \\
 & $1/9$ & Resize & 67.4 & 64.5 & +2.8 & 50.5 & 45.9 & +4.6 & 61.1 & 58.8 & +2.3 \\
 & $1/18$ & FastV & 63.8 & 37.4 & +26.4 & 42.9 & 19.6 & +23.3 & 57.2 & 37.2 & +20.0 \\
\SuppBand{12}{\textbf{Held-out}}
Qwen2.5-VL-7B & $1/9$ & IVC-Prune & 64.7 & 57.7 & +7.0 & 43.6 & 31.2 & +12.3 & 57.7 & 51.4 & +6.4 \\
 & $1/18$ & IVC-Prune & 58.9 & 47.7 & +11.2 & 32.3 & 16.8 & +15.5 & 52.0 & 43.0 & +9.0 \\
\addlinespace[2pt]
Qwen3-VL-8B & $1/9$ & IVC-Prune & 68.5 & 59.3 & +9.2 & 47.4 & 31.1$^{\text{R}}$ & +16.3 & 60.0 & 51.1 & +9.0 \\
 & $1/18$ & IVC-Prune & 61.8 & 50.8 & +11.1 & 31.2 & 17.8 & +13.4 & 52.9 & 45.3 & +7.6 \\
\addlinespace[2pt]
InternVL3.5-8B & $1/9$ & FastV & 66.3 & 53.3 & +13.0 & 51.3 & 36.5 & +14.8 & 60.4 & 50.2 & +10.2 \\
 & $1/18$ & FastV & 63.5 & 38.8 & +24.7 & 42.4 & 20.5 & +22.0 & 56.4 & 37.6 & +18.8 \\
\bottomrule
\end{tabular*}
\end{table*}

\subsection{Additional VLMs on the Held-Out Split}
\label{app:newmodels}
\label{sec:exp-newmodels}
We evaluate PyramidDrop and IVC-Prune, the strongest dev baselines, on 2,199 held-out expressions with
a target using an NVIDIA A100. FRAME-P outperforms both baselines on GLM-4.6V and MiMo-VL, and the margin
grows at the lower retention ratio. On GLM-4.6V at $1/18$, it stays within 0.7 points of the uncompressed
model (\cref{tab:extra-heldout}).

\subsection{Other Metrics, Capabilities and Sources}
\label{app:metrics}
\label{sec:exp-capability}
\label{app:family}
\Cref{tab:capability} compares FRAME-P with the strongest official method for each capability. An expression
can contribute to more than one capability. FRAME-P improves 33 of 42 comparisons after Holm correction,
with no significant regressions. The gains are largest on InternVL3.5 at $1/18$. For expressions with multiple
targets, this comparison scores the first predicted box. \Cref{tab:g1-multibox} evaluates all predicted boxes.
Across source datasets, the largest gains occur on the remote-sensing expressions in DIOR-RSVG (\cref{tab:family}).

\begin{table*}[tb]
\caption{\textbf{Results by capability on the held-out split} (Acc@0.5 in \%). Ours: FRAME-P; $\Delta$: paired
difference in points to the strongest official method (subscript: I = IVC-Prune, F = FastV, R = resize), whose
accuracy is Ours $-$ $\Delta$. $^{\ddagger}$: scored by the first box; all boxes in \cref{tab:g1-multibox}.}
\label{tab:capability}
\SuppTabWide
\setlength{\tabcolsep}{2.5pt}
\begin{tabular*}{\textwidth}{@{\extracolsep{\fill}}lc*{12}{c}@{}}
\toprule
& & \multicolumn{4}{c}{\textbf{Qwen2.5-VL-7B}} & \multicolumn{4}{c}{\textbf{Qwen3-VL-8B}} & \multicolumn{4}{c}{\textbf{InternVL3.5-8B}} \\
\cmidrule(lr){3-6} \cmidrule(lr){7-10} \cmidrule(l){11-14}
& & \multicolumn{2}{c}{\boldmath$1/9$} & \multicolumn{2}{c}{\boldmath$1/18$} & \multicolumn{2}{c}{\boldmath$1/9$} & \multicolumn{2}{c}{\boldmath$1/18$} & \multicolumn{2}{c}{\boldmath$1/9$} & \multicolumn{2}{c}{\boldmath$1/18$} \\
\cmidrule(lr){3-4} \cmidrule(lr){5-6} \cmidrule(lr){7-8} \cmidrule(lr){9-10} \cmidrule(lr){11-12} \cmidrule(l){13-14}
\textbf{Capability} & \boldmath$n$ & \textbf{Ours} & \boldmath$\Delta$ & \textbf{Ours} & \boldmath$\Delta$ & \textbf{Ours} & \boldmath$\Delta$ & \textbf{Ours} & \boldmath$\Delta$ & \textbf{Ours} & \boldmath$\Delta$ & \textbf{Ours} & \boldmath$\Delta$ \\
\midrule
S1 Scale & 788 & 48.1 & +2.2$_{\text{I}}$ & 44.8 & +7.9$_{\text{I}}$ & 52.4 & +12.1$_{\text{I}}$ & 46.8 & +13.2$_{\text{I}}$ & 45.1 & +12.6$_{\text{I}}$ & 41.8 & +18.5$_{\text{I}}$ \\
S2 Dense\,/\,distractors & 439 & 57.2 & +3.9$_{\text{I}}$ & 52.4 & +6.4$_{\text{I}}$ & 58.8 & +6.2$_{\text{I}}$ & 53.5 & +6.6$_{\text{I}}$ & 55.8 & +13.0$_{\text{F}}$ & 52.2 & +23.5$_{\text{F}}$ \\
S3 Attribute\,/\,part & 354 & 61.0 & +3.4$_{\text{I}}$ & 51.1 & +5.4$_{\text{I}}$ & 59.6 & +1.7$_{\text{I}}$ & 52.8 & +1.1$_{\text{I}}$ & 63.6 & +11.9$_{\text{F}}$ & 62.4 & +22.3$_{\text{F}}$ \\
S4 Relation & 373 & 79.4 & +6.7$_{\text{I}}$ & 70.5 & +4.6$_{\text{I}}$ & 85.5 & +4.8$_{\text{I}}$ & 78.8 & +7.2$_{\text{I}}$ & 83.4 & +11.5$_{\text{F}}$ & 79.1 & +23.3$_{\text{F}}$ \\
L1 Long expression & 429 & 80.4 & +9.3$_{\text{I}}$ & 73.7 & +13.1$_{\text{I}}$ & 82.1 & +8.4$_{\text{I}}$ & 75.5 & +12.1$_{\text{I}}$ & 75.5 & +12.6$_{\text{F}}$ & 74.4 & +24.0$_{\text{F}}$ \\
G1 Multi-target$^{\ddagger}$ & 334 & 75.7 & +12.6$_{\text{I}}$ & 70.4 & +22.5$_{\text{I}}$ & 76.6 & +11.1$_{\text{R}}$ & 65.9 & +16.5$_{\text{I}}$ & 74.3 & +11.7$_{\text{F}}$ & 71.0 & +23.1$_{\text{F}}$ \\
D1 Cross-domain & 364 & 42.9 & +9.9$_{\text{I}}$ & 41.2 & +17.3$_{\text{I}}$ & 55.5 & +10.7$_{\text{R}}$ & 50.5 & +18.7$_{\text{R}}$ & 56.9 & +8.5$_{\text{I}}$ & 54.1 & +15.9$_{\text{I}}$ \\
\midrule
P1 All single-target & 1{,}865 & 62.7 & +6.0$_{\text{I}}$ & 56.9 & +9.2$_{\text{I}}$ & 67.0 & +7.8$_{\text{I}}$ & 61.1 & +10.1$_{\text{I}}$ & 64.9 & +13.2$_{\text{F}}$ & 62.2 & +25.0$_{\text{F}}$ \\
\bottomrule
\end{tabular*}
\end{table*}

\begin{table*}[tb]
\caption{\textbf{Multi-target expressions scored by all boxes} (G1, held-out; F1 and all found in \%). Ref.: official
method with the highest F1 (I = IVC-Prune, F = FastV, R = resize); $\Delta$: F1 difference in points; Boxes/GT:
predicted boxes per target.}
\label{tab:g1-multibox}
\SuppTabWide
\begin{tabular*}{\textwidth}{@{\extracolsep{\fill}}lc*{7}{c}@{}}
\toprule
& & \multicolumn{2}{c}{\textbf{Boxes/GT}} & \multicolumn{3}{c}{\textbf{F1}} & \multicolumn{2}{c}{\textbf{All found}} \\
\cmidrule(lr){3-4} \cmidrule(lr){5-7} \cmidrule(l){8-9}
\textbf{Model} & \boldmath$r$ & \textbf{FRAME-P} & \textbf{Ref.} & \textbf{FRAME-P} & \textbf{Ref.} & \boldmath$\Delta$ & \textbf{FRAME-P} & \textbf{Ref.} \\
\midrule
Qwen2.5-VL & $1/9$ & 0.38 & 0.37 & 45.1 & 37.8$_{\text{I}}$ & +7.3 & 6.9 & 7.2 \\
 & $1/18$ & 0.38 & 0.37 & 39.1 & 28.3$_{\text{I}}$ & +10.8 & 2.7 & 4.2 \\
\addlinespace[2pt]
Qwen3-VL & $1/9$ & 0.36 & 0.40 & 44.7 & 43.2$_{\text{R}}$ & +1.5 & 1.2 & 9.6 \\
 & $1/18$ & 0.36 & 0.38 & 37.0 & 30.4$_{\text{R}}$ & +6.7 & 0.3 & 3.0 \\
\addlinespace[2pt]
InternVL3.5 & $1/9$ & 0.32 & 0.32 & 42.9 & 36.1$_{\text{F}}$ & +6.8 & 1.8 & 0.3 \\
 & $1/18$ & 0.32 & 0.31 & 40.5 & 27.1$_{\text{F}}$ & +13.4 & 0.3 & 0.0 \\
\bottomrule
\end{tabular*}
\end{table*}

\begin{table*}[tb]
\caption{\textbf{By source dataset} (dev and held-out pooled). Paired Acc@0.5 difference in points to the best
in-budget official method.}
\label{tab:family}
\SuppTabWide
\begin{tabular*}{\textwidth}{@{\extracolsep{\fill}}lc*{6}{c}@{}}
\toprule
& & \multicolumn{2}{c}{\textbf{Qwen2.5-VL-7B}} & \multicolumn{2}{c}{\textbf{Qwen3-VL-8B}} & \multicolumn{2}{c}{\textbf{InternVL3.5-8B}} \\
\cmidrule(lr){3-4} \cmidrule(lr){5-6} \cmidrule(l){7-8}
\textbf{Source} & \boldmath$n$ & \boldmath$1/9$ & \boldmath$1/18$ & \boldmath$1/9$ & \boldmath$1/18$ & \boldmath$1/9$ & \boldmath$1/18$ \\
\midrule
RefCOCO+ & 338 & +4.1 & +3.8 & +1.2 & +3.3 & +8.9 & +27.5 \\
RefCOCOg & 496 & +10.5 & +11.3 & +7.3 & +8.1 & +6.5 & +21.8 \\
gRefCOCO & 911 & +9.1 & +15.5 & +11.1 & +12.8 & +9.3 & +23.2 \\
RefCOCO & 259 & +1.5 & +0.0 & +3.1 & +2.7 & +12.4 & +31.7 \\
PACO & 218 & +6.4 & +13.8 & +8.7 & +0.9 & +5.5 & +13.8 \\
CrowdHuman & 135 & +8.1 & +6.7 & +11.1 & +5.9 & +5.9 & +22.2 \\
VisDrone & 206 & +4.4 & +12.1 & +7.8 & +10.2 & +11.2 & +18.4 \\
DIOR-RSVG & 426 & +13.4 & +17.4 & +15.5 & +23.2 & +12.2 & +39.7 \\
Ref-L4 & 265 & +3.8 & +8.7 & +7.9 & +14.3 & +13.2 & +30.6 \\
Flickr30k & 143 & $-$3.5 & +11.2 & +19.6 & +21.7 & +7.0 & +12.6 \\
\bottomrule
\end{tabular*}
\end{table*}

\subsection{Multiple Targets and No Target}
\label{app:refusal}
GRIP's primary score counts a hit on any matching target, whereas \cref{tab:g1-multibox} evaluates the full set of
predicted boxes on the 334 held-out expressions with at least two targets (G1). Every predicted box is matched
one-to-one to the targets at IoU $\geq 0.5$; F1 is computed per expression, and an expression counts as
\emph{all found} if every target is matched (GREC-style; requiring F1 $=1$ gives the same numbers up to $0.3$ points).
Boxes/GT is the number of predicted boxes per target, and the reference is the official method with the highest F1
on these expressions. Even uncompressed, the models list few of the targets: on dev, all targets are found for
$14.0\%$, $6.1\%$ and $0.6\%$ of the expressions on Qwen2.5-VL, Qwen3-VL and InternVL3.5, respectively.

For no-target expressions, \cref{tab:refusal} reports N-acc, the share of samples answered with no box. FRAME-P is
compared with the comparator of the main tables (``SOTA ref.'', the best in-budget method by Acc@0.5 on samples
with a target) and with the in-budget official method or resize that refuses most often (``most refusing'', with
its Acc@0.5). The held-out split was run only with the strongest official
methods of dev (as in \cref{tab:main-heldout}), so its most refusing method is the more refusing of S$^2$Prune and CDPruner, the two most refusing methods on dev.

\begin{table*}[tb]
\caption{\textbf{No-target samples} (in \%). N-acc: share of samples answered with no box; $\Delta$: paired difference
in points of FRAME-P to the reference. The most refusing method is listed with its Acc@0.5 on samples with a target. On InternVL3.5, no method refuses
a dev sample at $1/3$ to $1/9$ or a held-out sample at $1/18$; CDPruner is listed there for consistency.}
\label{tab:refusal}
\SuppTabWide
\setlength{\tabcolsep}{3pt}
\begin{tabular*}{\textwidth}{@{\extracolsep{\fill}}lccclcclccc@{}}
\toprule
& & & & \multicolumn{3}{c}{\textbf{SOTA ref.}} & \multicolumn{4}{c}{\textbf{Most refusing}} \\
\cmidrule(lr){5-7} \cmidrule(l){8-11}
\textbf{Model} & \textbf{Uncompr.} & \boldmath$r$ & \textbf{FRAME-P} & \textbf{Method} & \textbf{N-acc} & \boldmath$\Delta$ & \textbf{Method} & \textbf{N-acc} & \textbf{Acc@0.5} & \boldmath$\Delta$ \\
\SuppBand{11}{\textbf{Dev} (180 no-target samples)}
Qwen2.5-VL-7B & 2.8 & $1/3$ & 7.2 & IVC-Prune & 2.8 & +4.4 & S$^2$Prune & 33.3 & 46.3 & $-$26.1 \\
 &  & $2/9$ & 6.7 & IVC-Prune & 3.3 & +3.3 & S$^2$Prune & 36.7 & 29.7 & $-$30.0 \\
 &  & $1/9$ & 7.2 & IVC-Prune & 4.4 & +2.8 & S$^2$Prune & 40.6 & 10.7 & $-$33.3 \\
 &  & $1/18$ & 7.2 & IVC-Prune & 4.4 & +2.8 & S$^2$Prune & 48.3 & 3.3 & $-$41.1 \\
\addlinespace[2pt]
Qwen3-VL-8B & 17.2 & $1/3$ & 17.8 & IVC-Prune & 17.8 & +0.0 & S$^2$Prune & 32.2 & 47.0 & $-$14.4 \\
 &  & $2/9$ & 17.2 & IVC-Prune & 17.2 & +0.0 & S$^2$Prune & 34.4 & 36.6 & $-$17.2 \\
 &  & $1/9$ & 17.2 & IVC-Prune & 17.2 & +0.0 & CDPruner & 48.3 & 19.0 & $-$31.1 \\
 &  & $1/18$ & 16.7 & IVC-Prune & 16.7 & +0.0 & CDPruner & 55.6 & 10.4 & $-$38.9 \\
\addlinespace[2pt]
InternVL3.5-8B & 0.0 & $1/3$ & 0.0 & FastV & 0.0 & +0.0 & CDPruner & 0.0 & 47.7 & +0.0 \\
 &  & $2/9$ & 0.0 & Resize & 0.0 & +0.0 & CDPruner & 0.0 & 36.7 & +0.0 \\
 &  & $1/9$ & 0.0 & Resize & 0.0 & +0.0 & CDPruner & 0.0 & 21.6 & +0.0 \\
 &  & $1/18$ & 0.0 & FastV & 0.0 & +0.0 & CDPruner & 0.6 & 14.1 & $-$0.6 \\
\SuppBand{11}{\textbf{Held-out} (420 no-target samples)}
Qwen2.5-VL-7B & 3.6 & $1/9$ & 6.9 & IVC-Prune & 2.9 & +4.0 & S$^2$Prune & 42.6 & 10.2 & $-$35.7 \\
 &  & $1/18$ & 7.6 & IVC-Prune & 2.9 & +4.8 & S$^2$Prune & 48.3 & 3.3 & $-$40.7 \\
\addlinespace[2pt]
Qwen3-VL-8B & 15.5 & $1/9$ & 15.5 & IVC-Prune & 15.2 & +0.2 & S$^2$Prune & 47.1 & 19.8 & $-$31.7 \\
 &  & $1/18$ & 15.2 & IVC-Prune & 15.0 & +0.2 & CDPruner & 60.5 & 11.6 & $-$45.2 \\
\addlinespace[2pt]
InternVL3.5-8B & 0.0 & $1/9$ & 0.0 & FastV & 0.0 & +0.0 & CDPruner & 0.2 & 20.8 & $-$0.2 \\
 &  & $1/18$ & 0.0 & FastV & 0.0 & +0.0 & CDPruner & 0.0 & 12.8 & +0.0 \\
\bottomrule
\end{tabular*}
\end{table*}

\subsection{RefCOCO Family and Target Size}
\label{sec:exp-limits}
\label{app:more-discussion}
\label{sec:discussion}
We apply the configuration selected on GRIP's tune split to the standard grounding splits, testA and testB of
RefCOCO and RefCOCO+ and the umd test split of RefCOCOg, with 30,969 expressions in total. \Cref{tab:std-full} averages the five
splits equally, whereas the paired gains and intervals are computed over the pooled expressions. Excluding the 120
expressions shared with tune changes no gain by more than 0.1 points. The additional Qwen2.5-VL runs use an A100 with
the same code and settings; across the two machines, 1--2\% of individual predictions differ.
At $1/9$, FRAME-P improves all five splits on both Qwen models. On Qwen3-VL at $1/18$, its pooled gain narrows to
2.0 points over IVC-Prune. At higher retention ratios, FRAME-P achieves the best compressed results on every
split on Qwen2.5-VL and comes within one point of the uncompressed average (\cref{tab:std-high}).

\Cref{tab:size} groups examples into thirds by target area relative to image area (cut points 0.113 and 0.225).
The groups contain 10,318, 10,325 and 10,326 examples for the Qwen models and 10,326, 10,323 and 10,320 for
InternVL3.5, where the thirds were computed separately. On Qwen3-VL at $1/18$, FRAME-P scores higher on small and medium targets,
while IVC-Prune scores higher on large targets.

\begin{table*}[tb]
\caption{\textbf{RefCOCO family by target size} (Acc@0.5 in \%). FRAME-P\,/\,IVC: accuracy of each method; $\Delta$:
paired difference in points.}
\label{tab:size}
\SuppTabWide
\begin{tabular*}{\textwidth}{@{\extracolsep{\fill}}lc*{3}{cc}@{}}
\toprule
& & \multicolumn{2}{c}{\textbf{Small third}} & \multicolumn{2}{c}{\textbf{Middle third}} & \multicolumn{2}{c}{\textbf{Large third}} \\
\cmidrule(lr){3-4}\cmidrule(lr){5-6}\cmidrule(l){7-8}
\textbf{Model} & \boldmath$r$ & \textbf{FRAME-P\,/\,IVC} & \boldmath$\Delta$ & \textbf{FRAME-P\,/\,IVC} & \boldmath$\Delta$ & \textbf{FRAME-P\,/\,IVC} & \boldmath$\Delta$ \\
\midrule
Qwen2.5-VL & $1/9$ & 79.1\,/\,72.8 & $+6.3$ & 82.3\,/\,75.7 & $+6.6$ & 83.9\,/\,75.6 & $+8.3$ \\
 & $1/18$ & 72.5\,/\,59.8 & $+12.7$ & 73.3\,/\,63.5 & $+9.8$ & 73.0\,/\,64.8 & $+8.2$ \\
\addlinespace[2pt]
Qwen3-VL & $1/9$ & 80.7\,/\,74.9 & $+5.7$ & 86.5\,/\,82.4 & $+4.1$ & 87.3\,/\,86.4 & $+0.9$ \\
 & $1/18$ & 75.7\,/\,65.3 & $+10.4$ & 79.7\,/\,74.6 & $+5.1$ & 72.7\,/\,82.3 & $-9.6$ \\
\addlinespace[2pt]
InternVL3.5 & $1/9$ & 85.2\,/\,59.3 & $+25.9$ & 89.7\,/\,69.7 & $+20.0$ & 90.4\,/\,76.4 & $+14.0$ \\
\bottomrule
\end{tabular*}
\end{table*}

\begin{table*}[p]
\caption{\textbf{RefCOCO family, full results} (Acc@0.5 in \%). Avg: mean over the five splits; \textbf{bold}\,/\,\underline{underline}: best\,/\,second-best compressed result per model and ratio; venues in grey.}
\label{tab:std-full}\label{tab:std-high}
\SuppTabWide
\setlength{\tabcolsep}{3pt}
\begin{tabularx}{\textwidth}{@{}l*{7}{Y}@{}}
\toprule
& & \multicolumn{2}{c}{\textbf{RefCOCO}} & \multicolumn{2}{c}{\textbf{RefCOCO+}} & \textbf{RefCOCOg} & \\
\cmidrule(lr){3-4} \cmidrule(lr){5-6} \cmidrule(lr){7-7}
\textbf{Method} & \boldmath$r$ & \textbf{testA} & \textbf{testB} & \textbf{testA} & \textbf{testB} & \textbf{test} & \textbf{Avg} \\
\SuppBand{8}{\textbf{Qwen2.5-VL-7B}}
Full model & $1$ & 92.2 & 85.4 & 88.0 & 75.3 & 86.4 & 85.5 \\
\addlinespace[2pt]
FastV~\cite{chen2024image}\venue{ECCV'24} & $1/3$ & 53.1 & 60.3 & 49.0 & 51.7 & 59.5 & 54.7 \\
VisionZip~\cite{yang2024visionzip}\venue{CVPR'25} & $1/3$ & 82.1 & 73.8 & 76.8 & 63.3 & 74.6 & 74.1 \\
DivPrune~\cite{alvar2025divprune}\venue{CVPR'25} & $1/3$ & 84.3 & 72.4 & 78.7 & 62.7 & 75.5 & 74.7 \\
Resize & $1/3$ & 85.8 & 75.4 & 79.3 & 65.7 & 78.1 & 76.9 \\
N\"uwa~\cite{huang2026nuwa}\venue{ICLR'26} & $1/3$ & \tthird{88.6} & \tthird{81.5} & \tthird{83.6} & \tthird{70.8} & \tthird{83.0} & \tthird{81.5} \\
IVC-Prune~\cite{sun2026ivcprune}\venue{ICLR'26} & $1/3$ & \tsecond{91.7} & \tsecond{83.8} & \tsecond{87.0} & \tsecond{73.1} & \tsecond{85.5} & \tsecond{84.2} \\
\PaperTableOurs
\textbf{FRAME-P (ours)} & $1/3$ & \tbest{92.3} & \tbest{85.3} & \tbest{87.7} & \tbest{74.6} & \tbest{86.6} & \tbest{85.3} \\
\addlinespace[2pt]
FastV~\cite{chen2024image}\venue{ECCV'24} & $2/9$ & 33.3 & 41.7 & 31.0 & 35.6 & 40.3 & 36.4 \\
VisionZip~\cite{yang2024visionzip}\venue{CVPR'25} & $2/9$ & 67.2 & 56.8 & 60.7 & 48.3 & 57.7 & 58.1 \\
DivPrune~\cite{alvar2025divprune}\venue{CVPR'25} & $2/9$ & 71.4 & 58.0 & 66.5 & 49.9 & 60.2 & 61.2 \\
Resize & $2/9$ & 73.0 & 66.1 & 66.4 & 57.8 & 67.6 & 66.2 \\
N\"uwa~\cite{huang2026nuwa}\venue{ICLR'26} & $2/9$ & \tthird{85.2} & \tthird{77.9} & \tthird{78.7} & \tthird{66.4} & \tthird{79.4} & \tthird{77.5} \\
IVC-Prune~\cite{sun2026ivcprune}\venue{ICLR'26} & $2/9$ & \tsecond{90.8} & \tsecond{82.6} & \tsecond{85.0} & \tsecond{70.5} & \tsecond{83.7} & \tsecond{82.5} \\
\PaperTableOurs
\textbf{FRAME-P (ours)} & $2/9$ & \tbest{91.8} & \tbest{84.8} & \tbest{86.7} & \tbest{73.8} & \tbest{86.2} & \tbest{84.7} \\
\addlinespace[2pt]
FastV~\cite{chen2024image}\venue{ECCV'24} & $1/9$ & 12.8 & 16.3 & 11.8 & 12.3 & 14.0 & 13.4 \\
VisionZip~\cite{yang2024visionzip}\venue{CVPR'25} & $1/9$ & 31.0 & 24.7 & 26.7 & 20.7 & 24.4 & 25.5 \\
DivPrune~\cite{alvar2025divprune}\venue{CVPR'25} & $1/9$ & 36.6 & 26.2 & 33.2 & 21.9 & 27.7 & 29.1 \\
Resize & $1/9$ & 42.5 & 37.8 & 36.2 & 31.5 & 39.2 & 37.5 \\
N\"uwa~\cite{huang2026nuwa}\venue{ICLR'26} & $1/9$ & \tthird{74.0} & \tthird{68.3} & \tthird{64.8} & \tthird{56.1} & \tthird{69.4} & \tthird{66.5} \\
IVC-Prune~\cite{sun2026ivcprune}\venue{ICLR'26} & $1/9$ & \tsecond{83.5} & \tsecond{75.5} & \tsecond{77.1} & \tsecond{61.7} & \tsecond{74.2} & \tsecond{74.4} \\
\PaperTableOurs
\textbf{FRAME-P (ours)} & $1/9$ & \tbest{89.2} & \tbest{80.9} & \tbest{82.5} & \tbest{69.0} & \tbest{83.9} & \tbest{81.1} \\
\addlinespace[2pt]
FastV~\cite{chen2024image}\venue{ECCV'24} & $1/18$ & 8.6 & 6.8 & 7.5 & 5.0 & 8.1 & 7.2 \\
VisionZip~\cite{yang2024visionzip}\venue{CVPR'25} & $1/18$ & 8.5 & 10.4 & 7.1 & 8.3 & 8.6 & 8.6 \\
DivPrune~\cite{alvar2025divprune}\venue{CVPR'25} & $1/18$ & 13.9 & 10.6 & 12.1 & 8.8 & 11.6 & 11.4 \\
Resize & $1/18$ & 26.6 & 20.3 & 22.1 & 17.1 & 22.2 & 21.7 \\
N\"uwa~\cite{huang2026nuwa}\venue{ICLR'26} & $1/18$ & \tthird{56.0} & \tthird{55.9} & \tthird{45.0} & \tthird{42.2} & \tthird{53.9} & \tthird{50.6} \\
IVC-Prune~\cite{sun2026ivcprune}\venue{ICLR'26} & $1/18$ & \tsecond{72.8} & \tsecond{65.0} & \tsecond{65.2} & \tsecond{50.5} & \tsecond{60.2} & \tsecond{62.7} \\
\PaperTableOurs
\textbf{FRAME-P (ours)} & $1/18$ & \tbest{81.5} & \tbest{73.0} & \tbest{71.7} & \tbest{58.9} & \tbest{75.8} & \tbest{72.2} \\
\SuppBand{8}{\textbf{Qwen3-VL-8B}}
Full model & $1$ & 93.3 & 87.9 & 90.5 & 80.5 & 89.1 & 88.3 \\
\addlinespace[2pt]
FastV~\cite{chen2024image}\venue{ECCV'24} & $1/9$ & 33.6 & 32.7 & 28.7 & 28.1 & 33.9 & 31.4 \\
VisionZip~\cite{yang2024visionzip}\venue{CVPR'25} & $1/9$ & 33.9 & 31.6 & 28.3 & 26.6 & 29.6 & 30.0 \\
Resize & $1/9$ & \tthird{82.2} & \tthird{73.8} & \tthird{75.6} & \tthird{64.0} & \tthird{74.2} & \tthird{74.0} \\
IVC-Prune~\cite{sun2026ivcprune}\venue{ICLR'26} & $1/9$ & \tsecond{88.7} & \tsecond{81.1} & \tsecond{84.9} & \tsecond{73.1} & \tsecond{78.8} & \tsecond{81.4} \\
\PaperTableOurs
\textbf{FRAME-P (ours)} & $1/9$ & \tbest{91.2} & \tbest{83.7} & \tbest{87.8} & \tbest{75.8} & \tbest{84.5} & \tbest{84.6} \\
\addlinespace[2pt]
IVC-Prune~\cite{sun2026ivcprune}\venue{ICLR'26} & $1/18$ & \tbest{84.1} & \tsecond{75.4} & \tbest{79.6} & \tsecond{64.4} & \tsecond{69.1} & \tsecond{74.5} \\
\PaperTableOurs
\textbf{FRAME-P (ours)} & $1/18$ & \tsecond{82.4} & \tbest{75.9} & \tsecond{79.0} & \tbest{67.2} & \tbest{75.1} & \tbest{75.9} \\
\SuppBand{8}{\textbf{InternVL3.5-8B}}
Full model & $1$ & 94.7 & 88.4 & 92.5 & 82.5 & 89.7 & 89.6 \\
\addlinespace[2pt]
IVC-Prune~\cite{sun2026ivcprune}\venue{ICLR'26} & $1/9$ & 76.4 & 67.8 & 72.0 & 58.3 & 67.2 & 68.3 \\
FastV~\cite{chen2024image}\venue{ECCV'24} & $1/9$ & \tthird{83.2} & \tthird{77.2} & \tthird{78.9} & \tthird{69.2} & \tthird{78.0} & \tthird{77.3} \\
Resize & $1/9$ & \tsecond{92.5} & \tsecond{86.3} & \tsecond{89.5} & \tsecond{79.6} & \tsecond{86.4} & \tsecond{86.9} \\
\PaperTableOurs
\textbf{FRAME-P (ours)} & $1/9$ & \tbest{93.8} & \tbest{86.9} & \tbest{91.2} & \tbest{80.2} & \tbest{88.6} & \tbest{88.2} \\
\bottomrule
\end{tabularx}
\end{table*}

\subsection{General Vision-Language Benchmarks}
\Cref{tab:general-vqa-full} extends the Qwen2.5-VL comparison in Tab.~5 of the main paper to all four
retention ratios. FRAME-P leads the compressed methods on MME at every ratio. The ranking on the other
benchmarks varies with the task and ratio.

\begin{table*}[tb]
\caption{\textbf{General vision-language benchmarks} on Qwen2.5-VL at all four ratios (MME: summed score; others in
\%). \textbf{Bold}\,/\,\underline{underline}: best\,/\,second best among compressed methods; $^\dagger$: over budget,
not ranked.}
\label{tab:general-vqa-full}
\SuppTabWide
\begin{tabularx}{\textwidth}{@{}l*{10}{Y}@{}}
\toprule
& \multicolumn{5}{c}{\textbf{Retain \boldmath$1/3$ of visual tokens}} & \multicolumn{5}{c}{\textbf{Retain \boldmath$2/9$ of visual tokens}} \\
\cmidrule(lr){2-6} \cmidrule(l){7-11}
\textbf{Method} & \textbf{MMMU} & \textbf{ScienceQA} & \textbf{MME} & \textbf{MMBench} & \textbf{POPE} & \textbf{MMMU} & \textbf{ScienceQA} & \textbf{MME} & \textbf{MMBench} & \textbf{POPE} \\
\midrule
Full model & 51.89 & 87.36 & 2338.16 & 83.51 & 86.58 & 51.89 & 87.36 & 2338.16 & 83.51 & 86.58 \\
\midrule
FastV & 48.11 & 83.94 & 1996.17 & 78.26 & 83.22 & 46.44 & 82.05 & 1853.70 & 74.05 & 79.86 \\
VisionZip & 49.78 & 86.76 & 2219.58 & 81.96 & 85.35 & 48.67 & 85.37 & 2122.69 & 81.19 & 84.05 \\
DivPrune & 48.78 & 85.52 & 2214.64 & 81.62 & 84.79 & 48.89 & 84.93 & 2148.26 & 80.15 & 83.35 \\
Resize & \underline{50.78} & \textbf{87.90} & 2298.25 & 82.13 & 84.97 & 51.00 & 86.56 & 2251.27 & 81.62 & 81.49 \\
N\"uwa & 50.56 & \underline{87.65} & 2297.71 & \textbf{83.76} & 86.53 & 50.22 & \underline{87.41} & 2293.19 & \textbf{83.76} & 86.23 \\
IVC-Prune & 50.67 & \textbf{87.90} & \underline{2316.56} & \underline{83.59} & \textbf{87.07} & \underline{51.11} & \textbf{88.20} & \underline{2296.58} & 82.90 & \textbf{87.22} \\
\PaperTableOurs
\textbf{FRAME-P (ours)} & \textbf{52.33} & 87.06 & \textbf{2321.52} & 83.25 & \underline{86.94} & \textbf{51.78} & 86.81 & \textbf{2314.48} & \underline{83.25} & \underline{87.01} \\
\midrule
& \multicolumn{5}{c}{\textbf{Retain \boldmath$1/9$ of visual tokens}} & \multicolumn{5}{c}{\textbf{Retain \boldmath$1/18$ of visual tokens}} \\
\cmidrule(lr){2-6} \cmidrule(l){7-11}
\textbf{Method} & \textbf{MMMU} & \textbf{ScienceQA} & \textbf{MME} & \textbf{MMBench} & \textbf{POPE} & \textbf{MMMU} & \textbf{ScienceQA} & \textbf{MME} & \textbf{MMBench} & \textbf{POPE} \\
\midrule
FastV & 42.56 & 77.84 & 1511.49 & 56.36 & 70.51 & 40.56 & 74.32 & 1085.19 & 40.29 & 41.96 \\
VisionZip & 46.89 & 82.85 & 1861.62 & 77.41 & 79.58 & 45.22 & 80.12 & 1572.35 & 71.05 & 71.75 \\
DivPrune & 47.00 & 82.45 & 1968.55 & 76.29 & 79.05 & 45.33 & 79.77 & 1749.60 & 68.73 & 71.89 \\
Resize & 50.44 & 84.38 & 2151.71 & 79.04 & 77.47 & 47.22 & 82.25 & 1978.86 & 74.66$^\dagger$ & 73.04 \\
N\"uwa & 49.22 & 86.22 & 2220.36 & \underline{82.13} & 85.58 & 48.89 & 86.22 & 2136.56 & 80.76 & 84.89 \\
IVC-Prune & \underline{50.89} & \textbf{87.75} & \underline{2305.77} & \textbf{83.16} & \underline{87.11} & \textbf{51.22} & \textbf{87.90} & \underline{2283.57} & \textbf{83.16} & \textbf{87.29} \\
\PaperTableOurs
\textbf{FRAME-P (ours)} & \textbf{51.78} & \underline{87.06} & \textbf{2315.68} & \textbf{83.16} & \textbf{87.19} & \underline{50.78} & \underline{87.41} & \textbf{2286.24} & \underline{82.99} & \underline{87.13} \\
\bottomrule
\end{tabularx}
\end{table*}

\section{Efficiency and Qualitative Results}
\label{app:efficiency}

\subsection{Latency and Compute}
Each run uses one RTX PRO 6000 GPU with batch size one and greedy decoding. We time the first 300 expressions of the shuffled RefCOCO-family test file at native resolution (369 visual tokens
on average) and the first 100 with every image resized to $1344\times1344$ (2,304 tokens), discarding the first 10
and 5 expressions, respectively, as warm-up. Latency is the wall time from preprocessing to the decoded text;
TTFT is measured up to the first logits with a device synchronization.
At high resolution, resize uses the same image at $448\times448$, FRAME-P + resize resizes it to a third of the
pixels ($756^2$ on Qwen2.5-VL, $768^2$ on Qwen3-VL) and keeps a third of the resulting tokens, and we also record
the peak GPU memory.

\begin{table*}[tb]
\caption{\textbf{Measured efficiency of Qwen2.5-VL-7B.} Prefill TFLOPs (vision tower + LLM), TTFT (ms), median latency
(ms; speedup over the full model) and peak memory (GB). At $1344^2$, resize uses $448^2$ inputs and FRAME-P + resize
$756^2$ inputs with 243 kept tokens; SparseVLM has no released schedule for $1/18$ (--). The $1/18$ cells of
PyramidDrop and FRAME-base and FRAME-P + resize at $1344^2$ were measured in separate runs, each against the full
model of the same run (640 and 916\,ms).}
\label{tab:eff}\label{tab:eff-full}
\SuppTabWide
\begin{tabularx}{\textwidth}{@{}lYYcYYcYYcY@{}}
\toprule
& \multicolumn{3}{c}{\textbf{Native resolution, \boldmath$r = 1/9$}} & \multicolumn{3}{c}{\textbf{Native resolution, \boldmath$r = 1/18$}} & \multicolumn{4}{c}{\textbf{High resolution (\boldmath$1344^2$), \boldmath$r = 1/9$}} \\
\cmidrule(lr){2-4} \cmidrule(lr){5-7} \cmidrule(l){8-11}
\textbf{Method} & \textbf{TFLOPs} & \textbf{TTFT} & \textbf{Latency} & \textbf{TFLOPs} & \textbf{TTFT} & \textbf{Latency} & \textbf{TFLOPs} & \textbf{TTFT} & \textbf{Latency} & \textbf{Memory} \\
\midrule
Full model & 7.7 & 70 & 626 (1.00$\times$) & 7.7 & 70 & 626 (1.00$\times$) & 46.9 & 366 & 969 (1.00$\times$) & 17.1 \\
\midrule
FastV & 3.7 & 76 & 679 (0.92$\times$) & 3.5 & 73 & 663 (0.94$\times$) & 20.0 & 414 & 1063 (0.91$\times$) & 30.4 \\
PyramidDrop & 5.1 & 64 & 634 (0.99$\times$) & 4.8 & 62 & 645 (0.99$\times$) & 29.0 & 253 & 828 (1.17$\times$) & 18.4 \\
SparseVLM & 3.6 & 57 & 621 (1.01$\times$) & -- & -- & -- & 19.6 & 221 & 792 (1.22$\times$) & 19.5 \\
VisionZip & 3.4 & 56 & 608 (1.03$\times$) & 3.1 & 53 & 600 (1.04$\times$) & 17.9 & 235 & 810 (1.20$\times$) & 30.4 \\
DivPrune & 3.4 & 54 & 605 (1.04$\times$) & 3.1 & 52 & 598 (1.05$\times$) & 17.9 & 206 & 785 (1.24$\times$) & 17.1 \\
N\"uwa & 3.9 & 80 & 645 (0.97$\times$) & 3.6 & 117 & 653 (0.96$\times$) & 21.3 & 445 & 1027 (0.94$\times$) & 30.9 \\
IVC-Prune & 5.9 & 63 & 622 (1.01$\times$) & 5.8 & 62 & 620 (1.01$\times$) & 34.5 & 268 & 847 (1.14$\times$) & 17.1 \\
Resize & 1.6 & 36 & 570 (1.10$\times$) & 1.2 & 31 & 557 (1.12$\times$) & 5.6 & 61 & 625 (1.55$\times$) & 16.7 \\
FRAME-base & 5.9 & 64 & 619 (1.01$\times$) & 5.8 & 64 & 639 (1.00$\times$) & 34.5 & 268 & 854 (1.13$\times$) & 17.1 \\
\midrule
\PaperTableOurs
\textbf{FRAME-P (ours)} & 5.9 & 66 & 619 (1.01$\times$) & 5.8 & 64 & 616 (1.02$\times$) & 34.5 & 273 & 865 (1.12$\times$) & 17.1 \\
\PaperTableOurs
\textbf{FRAME-P + resize (ours)} & 2.7 & 43 & 586 (1.07$\times$) & 2.1 & 38 & 578 (1.08$\times$) & 11.8 & 109 & 698 (1.31$\times$) & 16.8 \\
\bottomrule
\end{tabularx}
\end{table*}

Mid-layer pruning reduces prefill computation only from layer $K$ onward. At native RefCOCO resolutions, box
decoding dominates latency, and FRAME-P runs about as fast as IVC-Prune. At $1344\times1344$, FRAME-P reduces
Qwen2.5-VL latency from 969 to 865\,ms while using the same peak memory as the full model
(\cref{tab:eff}), which also reports the lower ratio; \cref{tab:eff-full-b} reports the other models.
At native resolution, FRAME-P speeds up InternVL3.5 by about $1.3\times$ and reduces its TTFT from 336 to 232\,ms.

\begin{table*}[tb]
\caption{\textbf{Measured efficiency of Qwen3-VL-8B and InternVL3.5-8B} (protocol of \cref{tab:eff}). Speedups of
InternVL3.5 have one decimal, as its full-model latency varies by about 5\% between runs. At $1344^2$, FRAME-P +
resize uses $768^2$ inputs with 192 kept tokens. DivPrune, FRAME-P + resize and the $1/18$ rows at $1344^2$ and
VisionZip, DivPrune and the $1/18$ rows on InternVL3.5 were measured in separate runs, each against the full model
of the same run (914, 920 for FRAME-P + resize, and 1005\,ms). --: not applicable, as InternVL3.5 tiles the input into $448^2$ tiles.}
\label{tab:eff-full-b}
\SuppTabWide
\begin{tabularx}{\textwidth}{@{}lcYYcYYcYYc@{}}
\toprule
& & \multicolumn{3}{c}{\textbf{Qwen3-VL, native resolution}} & \multicolumn{3}{c}{\textbf{Qwen3-VL, \boldmath$1344^2$}} & \multicolumn{3}{c}{\textbf{InternVL3.5, native tiling}} \\
\cmidrule(lr){3-5} \cmidrule(lr){6-8} \cmidrule(l){9-11}
\textbf{Method} & \boldmath$r$ & \textbf{TFLOPs} & \textbf{TTFT} & \textbf{Latency} & \textbf{TFLOPs} & \textbf{TTFT} & \textbf{Latency} & \textbf{TFLOPs} & \textbf{TTFT} & \textbf{Latency} \\
\midrule
Full model & $1$ & 6.3 & 64 & 712 (1.00$\times$) & 40.0 & 260 & 937 (1.00$\times$) & 43.2 & 336 & 1033 (1.0$\times$) \\
\midrule
FastV & $1/9$ & 2.8 & 59 & 795 (0.89$\times$) & 17.6 & 646 & 1417 (0.66$\times$) & 13.1 & 132 & 638 (1.6$\times$) \\
VisionZip & $1/9$ & 2.6 & 42 & 682 (1.04$\times$) & 16.3 & 173 & 824 (1.14$\times$) & 11.3 & 126 & 610 (1.6$\times$) \\
DivPrune & $1/9$ & 2.6 & 41 & 683 (1.04$\times$) & 16.3 & 147 & 821 (1.11$\times$) & 11.3 & 121 & 605 (1.7$\times$) \\
IVC-Prune & $1/9$ & 4.9 & 57 & 707 (1.01$\times$) & 30.8 & 220 & 881 (1.06$\times$) & 27.3 & 232 & 793 (1.3$\times$) \\
Resize & $1/9$ & 1.4 & 32 & 676 (1.05$\times$) & 4.5 & 48 & 707 (1.33$\times$) & 5.3 & 63 & 544 (1.9$\times$) \\
\PaperTableOurs
\textbf{FRAME-P (ours)} & $1/9$ & 4.9 & 58 & 713 (1.00$\times$) & 30.8 & 225 & 886 (1.06$\times$) & 27.3 & 232 & 794 (1.3$\times$) \\
\PaperTableOurs
\textbf{FRAME-P + resize (ours)} & $1/9$ & 2.3 & 41 & 695 (1.02$\times$) & 9.8 & 86 & 748 (1.23$\times$) & -- & -- & -- \\
\midrule
IVC-Prune & $1/18$ & 4.8 & 56 & 697 (1.02$\times$) & 30.3 & 213 & 878 (1.04$\times$) & 26.4 & 225 & 782 (1.3$\times$) \\
\PaperTableOurs
\textbf{FRAME-P (ours)} & $1/18$ & 4.8 & 57 & 703 (1.01$\times$) & 30.3 & 219 & 878 (1.04$\times$) & 26.4 & 224 & 778 (1.3$\times$) \\
\bottomrule
\end{tabularx}
\end{table*}

On GRIP dev, we compare each variant with the strongest tested baseline that uses no more LLM prefill FLOPs.
At $1/18$, FRAME-P alone trails resize on Qwen3-VL at the same prefill cost. Adding FRAME-P to resize
improves accuracy by 8.1 points over the lower-cost resize baseline at that ratio, with no clear gain at
the other ratios. On InternVL3.5, FRAME-P trails FastV at $1/18$, with no clear difference at higher ratios.

\subsection{Qualitative Examples}
\label{app:qual}
\begin{figure*}[p]
  \centering
  \includegraphics[width=\textwidth]{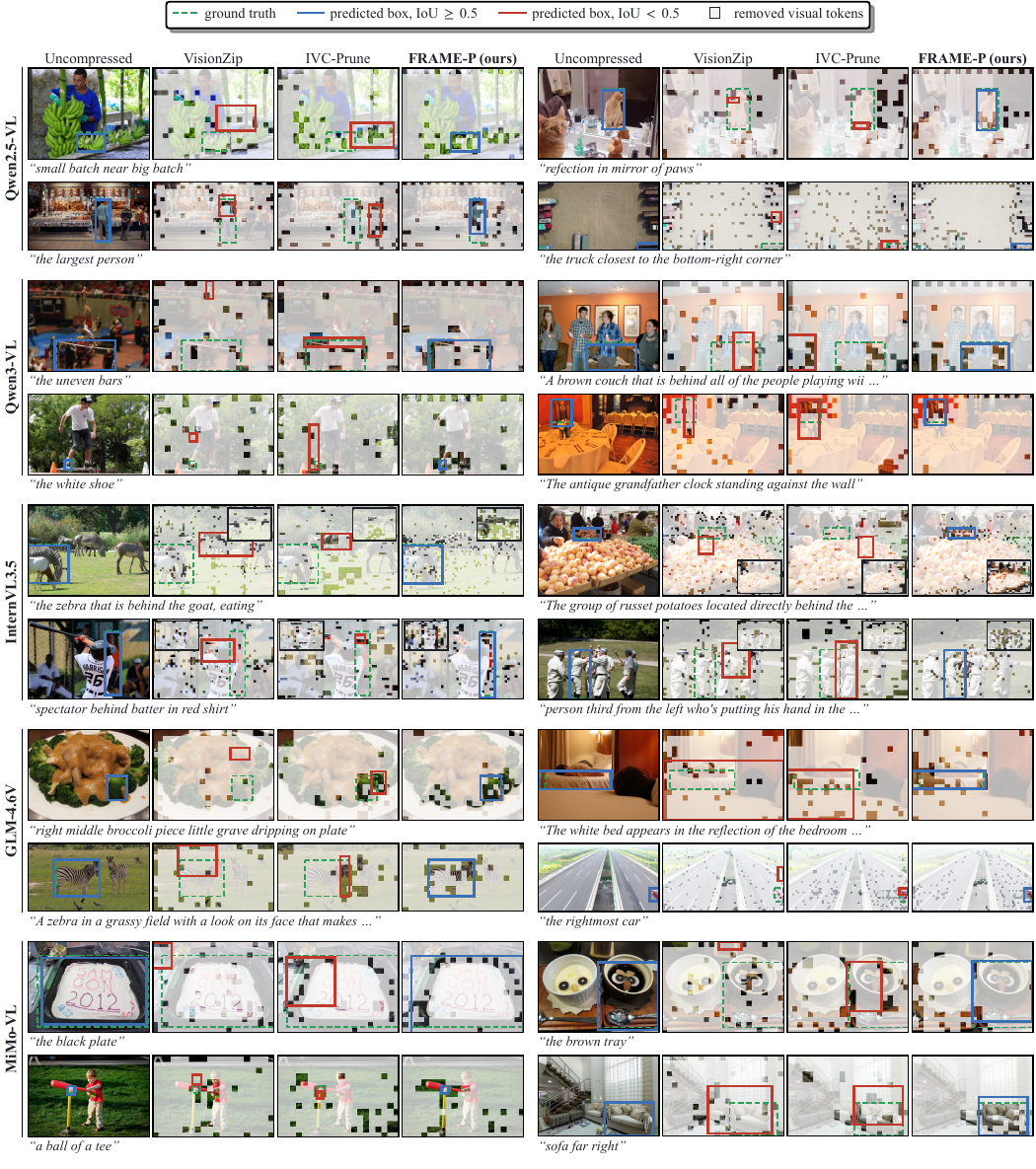}
  \caption{\textbf{Qualitative examples} on GRIP dev at $1/9$, four expressions per model. Removed visual tokens are
  masked; on InternVL3.5 the inset is the thumbnail. Expressions longer than the panel are cut.}
  \label{fig:qual}
\end{figure*}

\Cref{fig:qual} shows four GRIP dev expressions for each of the five models at $1/9$, with VisionZip and IVC-Prune
as baselines. The examples are selected among the samples on which the uncompressed model and FRAME-P are correct
and both baselines are wrong ($6.4$--$7.8\%$ of the 1{,}019 single-target dev samples on Qwen3-VL, GLM-4.6V and
MiMo-VL), so they illustrate the failures of the baselines and are not a random sample.
The baselines keep few tokens on the target or lose its position: their boxes are displaced or land on another
object, whereas FRAME-P's keep set covers the target and its box stays on it. On InternVL3.5, the inset shows which
thumbnail tokens are kept. The expressions are shown as they appear in the source datasets.

\SuppFloatBarrier

\SuppFloatBarrier

\end{document}